%% file: main.tex
\pdfoutput=1
\documentclass[twocolumn]{article}

\usepackage{microtype}
\usepackage{graphicx}
\usepackage{subcaption}
\usepackage{booktabs}
\usepackage{tabularx}
\usepackage{adjustbox}
\usepackage{xcolor}
\usepackage{colortbl}
\usepackage{tcolorbox}
\usepackage{hyperref}

\newcolumntype{C}{>{\centering\arraybackslash}X}

\definecolor{caseframe}{HTML}{CBD5E1}
\definecolor{casehead}{HTML}{F1F5F9}
\definecolor{casetitle}{HTML}{0F172A}
\definecolor{failred}{HTML}{B91C1C}
\definecolor{passgreen}{HTML}{15803D}
\newtcolorbox{casebox}[1]{
  colback=white,
  colframe=caseframe,
  colbacktitle=casehead,
  coltitle=casetitle,
  fonttitle=\bfseries\small,
  title={#1},
  boxrule=0.7pt,
  arc=2.5pt,
  left=8pt,
  right=8pt,
  top=6pt,
  bottom=6pt,
  toptitle=4pt,
  bottomtitle=4pt,
  before skip=8pt,
  after skip=8pt
}

\usepackage[preprint]{preprint}

\usepackage{amsmath}
\usepackage{amssymb}
\usepackage{mathtools}
\usepackage{amsthm}
\usepackage[capitalize,noabbrev]{cleveref}

\theoremstyle{plain}
\newtheorem{theorem}{Theorem}
\newtheorem{proposition}[theorem]{Proposition}

\theoremstyle{definition}

\theoremstyle{remark}

\papertitle{ReSink: Why Retaining Recurrent State Breaks Attention Sinks in Hybrid LLMs}
\papertitlerunning{ReSink: Why Retaining Recurrent State Breaks Attention Sinks in Hybrid LLMs}

\paperauthor[1]{Mingfei Lu}
\paperauthor[2]{Xixuan Hao}
\paperauthor[3]{Zinuo Li}
\paperauthor[4]{Xichong Zhang}
\paperauthor[1]{Zhuo Cai}
\paperaffiliation[1]{University of Technology Sydney}
\paperaffiliation[2]{The Hong Kong University of Science and Technology (Guangzhou)}
\paperaffiliation[3]{The University of Western Australia}
\paperaffiliation[4]{The Hong Kong University of Science and Technology}
\papercorrespondingauthor{Mingfei Lu}{mingfei.lu@student.uts.edu.au}
\paperdate{\today}
\paperkeywords{Hybrid LLMs, Attention Sinks, KV Cache Eviction, Inference Systems, vLLM}

\paperabstract{%
Hybrid language models interleave fixed-size linear recurrence with softmax attention to bound long-context KV-cache memory during serving.
Yet evicting historical KV entries while retaining valid recurrent states drives hybrid models into severe repetition loops, whereas pure-attention controls remain stable.
Across nine hybrid families, we find that a zero initial linear state maps any boundary word to a shared sink key and a non-zero sink value.
Carrying either short-convolution or recurrent state across an eviction seam erases this trigger and strips the boundary sink across layers.
Because downstream recurrent layers also depend on that non-zero sink value, zero-value virtual sinks that work on pure Transformers still induce state drift in hybrid models.
This diagnosis leads directly to \textsc{ReSink}, a training-free rule that evaluates only the boundary token from a zero linear state while passing prefix states to all subsequent tokens.
\textsc{ReSink} uses no extra KV slots or special tokens, avoids RoPE drift on pinned sinks, and adds under $0.7\%$ latency overhead.
Across seven KV eviction policies, three sparse routers, long-video QA, and mid-CoT reasoning, \textsc{ReSink} consistently outperforms prior sink remedies without extra KV slots. It maintains stable perplexity and loop-free generation up to $1\text{M}$ tokens, and integrates directly into unmodified vLLM and SGLang to substantially improve valid goodput.
}

\begin{document}

\twocolumn[\maketitlehero]

\input{sections/01_intro}
\input{sections/02_related}
\input{sections/03_method}
\input{sections/04_eval}
\input{sections/05_conclusion}

\bibliography{references}
\bibliographystyle{preprint}

\newpage
\onecolumn
\input{sections/appendix}

\end{document}

%% file: sections/01_intro.tex
\section{Introduction}
\label{sec:intro}

Modern long-context architectures increasingly pair state-space or linear-attention layers, such as Mamba-2~\citep{dao2024transformers}, Gated DeltaNet (GDN)~\citep{yang2024gated}, and Kimi Delta Attention (KDA)~\citep{kimi2025linear}, with full softmax attention at roughly a 3:1 ratio~\citep{lieber2024jamba,glorioso2024zamba2,blakeman2025nemotron,zuo2025falcon,qwen2025qwen3}. While the $75\%$ recurrent layers compress history into a constant-size state, the remaining $25\%$ attention layers still grow linearly with context length and account for over $90\%$ of long-context cache memory. Keeping serving memory bounded at  long horizons or high concurrency therefore relies on \emph{memory decoupling}: evicting or windowing historical KV entries while retaining the compact recurrent state~\citep{pan2025marconi,spool2026hybrid}.

\begin{figure*}[t]
  \centering
  \includegraphics[width=\textwidth]{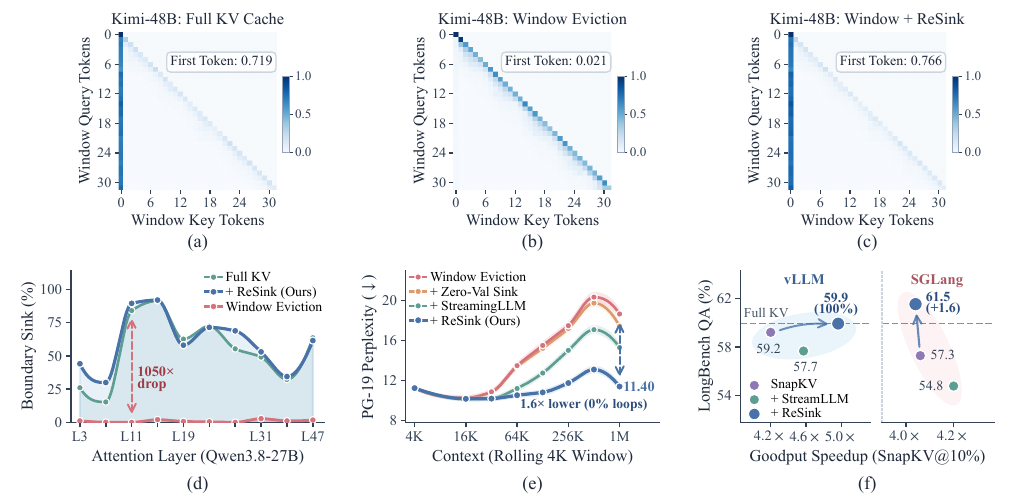}
  \vspace{-14pt}
  \caption{\textbf{Boundary-Sink Collapse Under Hybrid KV Eviction and Recovery with \textsc{ReSink}.} \textbf{(a--c)} Mean active-window causal attention maps on Kimi-Linear-48B: evicting prefix KV while retaining recurrent states erases the first-token sink column, and \textsc{ReSink} restores it. \textbf{(d)} Layer-wise boundary-sink share across Qwen3.8-27B collapses under window KV eviction and recovers at every layer with \textsc{ReSink}. \textbf{(e)} Continuous $4\text{K}\to 1\text{M}$ PG-19 streaming perplexity under a rolling $4\text{K}$ KV window, where prior sink baselines diverge past $64\text{K}$ while zero-slot \textsc{ReSink} stays stable to $1\text{M}$. \textbf{(f)} LongBench QA F1 versus valid goodput speedup under SnapKV@10\% in vLLM and SGLang: StreamingLLM drops below unpatched SnapKV, whereas \textsc{ReSink} matches or exceeds Full-KV accuracy at $4\times$--$5\times$ goodput.}
  \label{fig:teaser}
  \vspace{-8pt}
\end{figure*}

In Figure~\ref{fig:teaser}, decoupling the KV cache from the recurrent state breaks generation across hybrid models. Evicting prefix KV entries while keeping valid recurrent states drives hybrid models into repetition loops and broken structured outputs, whereas pure-attention controls under the same zero-KV cut stay stable. Prior KV-compression methods do not fix this problem because they treat attention sinks as static KV entries independent of recurrent state. Policies that drop early tokens, such as zero-KV offloading, sliding windows, value-norm pruning~\citep{park2026valuediff}, and dynamic sparse routers~\citep{lu2025moba,yuan2025nsa,deepseek2025v32}, do not protect the initial sink, while carried linear states prevent a new one from forming. Pinning token~$0$ with StreamingLLM~\citep{xiao2024streamingllm} or SinkTrack~\citep{liu2026sinktrack} reserves permanent KV slots and still loses accuracy to long-range RoPE decay, even after positional re-indexing~\citep{zhu2026rirope}. Attention-only merging and virtual-sink patches~\citep{miller2023offbyone,zhang2024cam,tang2025razorattention} leave downstream recurrent states uncalibrated, so serving engines~\citep{kwon2023vllm,zheng2024sglang,pan2025marconi} must either keep full prefix KV alongside recurrent state or recompute evicted prefixes.

Analyzing 18 hybrid checkpoints across nine model families reveals why this happens (Figures~\ref{fig:arch_xray} and~\ref{fig:mechanism}). When a hybrid model starts from a zero linear state, upstream layers map the first token, regardless of what word it is, to a nearly identical representation with a shared sink key and a non-zero value. When historical KV entries are evicted while non-zero convolution and recurrent states are carried over, however, the new segment's first token looks like an interior token and no longer forms this sink. Moreover, because subsequent recurrent layers rely on that non-zero sink value, simply adding a zero-value virtual sink to the attention denominator also fails on hybrid models.

This diagnosis points to a simple fix, \textbf{\textsc{ReSink}}, which decouples boundary anchoring from state propagation. At an eviction seam, \textsc{ReSink} runs only the first token from a zero linear state to rebuild a fresh sink at the boundary, while passing prefix states to subsequent tokens. Fused in-place into a single linear-attention pass, it requires no training, extra KV slots, or special tokens, with negligible latency overhead. By forming a fresh local sink with a non-zero value at each seam, \textsc{ReSink} avoids both long-range RoPE decay on pinned tokens and downstream recurrent-state drift. Our main contributions are twofold.

\noindent\textbf{Mechanistic Diagnosis.} We show across 18 hybrid models from nine families how retaining linear states erases boundary sinks and breaks zero-value virtual sinks.

\noindent\textbf{Training-Free Decoupling.} We propose \textsc{ReSink}, a zero-slot rule with exact layer-wise sink recovery in Proposition~\ref{thm:exact}, realized in a fused kernel that restores stability across KV eviction, sparse routing, multimodal reasoning, $1\text{M}$-token streaming, and unmodified vLLM and SGLang serving.

%% file: sections/02_related.tex
\section{Related Work}
\label{sec:related}

\textbf{Hybrid Sequence Architectures.}
Modern foundation models combine linear recurrence, such as Mamba-2/3~\citep{dao2024transformers,lahoti2026mamba3}, GDN~\citep{yang2024gated}, and KDA~\citep{kimi2025linear}, with softmax attention to balance $O(1)$ memory and exact recall. These layers are interleaved either sequentially~\citep{lieber2024jamba,glorioso2024zamba,glorioso2024zamba2,ren2024samba,blakeman2025nemotron,qwen2025qwen3} or in parallel~\citep{dong2024hymba,zuo2025falcon}. Although recurrent layers compress history into tens of megabytes, the remaining $25\%$ attention layers still incur $O(L)$ KV growth. Prior architectural work largely treats the two pathways as independent, leaving unexamined how upstream recurrent state alters downstream attention boundaries when KV history is truncated.

\textbf{Attention Sinks, Calibration, and Virtual Sinks.}
In pure Transformers, causal masking breaks token-$0$ symmetry and concentrates excess probability on the initial token, closely linked to massive activations~\citep{xiao2024streamingllm,sun2024massive,gu2025when,barbero2025why}; \citet{dong2024hymba} absorb this mass with pretrained meta-tokens. At inference time, ACT~\citep{yu2024act} damps mid-sequence sink attention, while SinkTrack~\citep{liu2026sinktrack} enriches a pinned token-$0$ entry via prefix cross-attention. Although QK-Norm~\citep{dehghani2023scaling} and gated attention~\citep{qiu2025gated,qiu2026unified} suppress activation spikes by framing sinks as outlier-driven rescaling and were reported to be attention-sink-free, subsequent analyses~\citep{sun2026spike,park2026valuediff} and our measurements show that low-norm directional boundary sinks still persist. Because pure-Transformer sinks act mainly as passive denominator normalizers, sparse attention designs often inject scalar zero-value virtual sinks ($v_0 = \mathbf{0}$) akin to Softmax-1~\citep{miller2023offbyone}. SinkState~\citep{jiang2026sinkstate} identified low-rank ``linear attention sinks'' inside recurrent states to compress state memory via online SVD. In contrast, we show that downstream softmax sinks in hybrids originate upstream from zero-state linear truncation and supply a non-zero residual bias ($\pi_0 W_O(g_t \odot v_*) \neq \mathbf{0}$), explaining why prefix carry-over strips them and why zero-value sinks fail on hybrids.

\textbf{KV Eviction, Sparse Routing, and Hybrid Serving.}
Training-free KV evictors, including H2O~\citep{zhang2023h2o}, TOVA~\citep{oren2024tova}, SnapKV~\citep{li2024snapkv}, PyramidKV~\citep{cai2024pyramidkv}, DuoAttention~\citep{xiao2025duoattention}, CriticalKV~\citep{feng2025criticalkv}, ValueDiff~\citep{park2026valuediff}, R-KV~\citep{cai2025rkv}, and ThinKV~\citep{thinkv2025}, assume pure-Transformer geometry. Cache merging (CaM~\citep{zhang2024cam}), compensation tokens (RazorAttention~\citep{tang2025razorattention}), and sparse routers (MoBA~\citep{lu2025moba}, NSA~\citep{yuan2025nsa}, DSA~\citep{deepseek2025v32}, RiRoPE~\citep{zhu2026rirope}) share this assumption. On hybrid models, low-norm early anchors are mis-evicted by ValueDiff, diluted $1/|E|$ by RazorAttention and MoBA, and left unrecovered by CaM, whereas learned predictors such as GateSight~\citep{li2026gatesight} train auxiliary MLPs rather than fixing boundary desynchronization. Engines such as vLLM~\citep{kwon2023vllm}, SGLang~\citep{zheng2024sglang}, Marconi~\citep{pan2025marconi}, AVMP~\citep{nguyen2026avmp}, and Tail-Replay~\citep{tailreplay2026} optimize state paging or couple recurrent states to full KV caches. Spool~\citep{spool2026hybrid} expires old recurrent blocks yet relies on $+1$-slot sink pinning (StreamingLLM), which suffers post-RoPE drift and uncleaned seam convolutions. Modular KV reuse methods~\citep{gim2024promptcache,yao2025cacheblend,hu2025epic,hypic2026,linearkv2026} handle $>1$-sink competition under full KV; \textsc{ReSink} resolves the $0$-sink failure under KV eviction.

%% file: sections/03_method.tex
\section{Mechanistic Diagnosis and \textsc{ReSink}}
\label{sec:mech}

\subsection{Problem Setup}
\label{sec:prelim}
\label{sec:mech_ruleout}

Consider an $L$-layer hybrid language model that interleaves linear recurrence layers $\mathcal{L}_{\text{lin}}$ with full-attention layers $\mathcal{L}_{\text{attn}}$. Let $h_t^{(l)} \in \mathbb{R}^D$ denote the residual hidden state of token $t$ entering layer $l$. At each linear layer $l \in \mathcal{L}_{\text{lin}}$, the projected input $z_t = W_{\text{in}}\operatorname{Norm}(h_t^{(l)})$ first passes through an unbiased depthwise short convolution of width $W$ and a $\operatorname{SiLU}$ activation to produce $(q_t, k_t, v_t)$:
\begin{align}
  u_{t,c} &= \sum_{m=0}^{W-1} w_{c,m} z_{t-m,c}, \nonumber \\
  \tilde{z}_t &= \operatorname{SiLU}(u_t) \;\mapsto\; (q_t, k_t, v_t).
  \label{eq:conv_channel}
\end{align}
Given $(q_t, k_t, v_t)$, the layer updates its recurrent state ($\alpha_t \in (0,1)$, diagonal in KDA; $\beta_t > 0$) and reads out $o_t$:
\begin{align}
  S_t &= \alpha_t S_{t-1}(I - \beta_t k_t k_t^\top) + \beta_t v_t k_t^\top, \nonumber \\
  o_t &= S_t q_t.
  \label{eq:rec_update}
\end{align}
Finally, a gated projection writes $o_t$ back into the Pre-Norm residual stream before the FFN:
\begin{align}
  h_{\text{mid},t}^{(l)} &= h_t^{(l)} + W_{\text{out}}\operatorname{GateNorm}(o_t), \nonumber \\
  h_t^{(l+1)} &= h_{\text{mid},t}^{(l)} + \operatorname{FFN}\bigl(\operatorname{Norm}(h_{\text{mid},t}^{(l)})\bigr).
  \label{eq:res_writeback}
\end{align}
At each downstream full-attention layer $l \in \mathcal{L}_{\text{attn}}$, $h_t^{(l)}$ passes through an entry RMSNorm and key--value projections $(W_K, W_V)$ to append $(k_t^{(l)}, v_t^{(l)})$ to the KV cache.

\paragraph{KV-Eviction Serving Setting.}
After processing a prefix, a serving engine bounds memory by truncating, evicting, or sparsely routing each attention layer's historical KV cache down to $M \ge 0$ retained entries $(K_{\text{mem}}^{(l)}, V_{\text{mem}}^{(l)})$, while preserving each linear layer's compact cross-segment state: the short-convolution buffer $C_{\text{pre}}^{(l)} = [z_{-1}, \dots, z_{-(W-1)}]$ and the recurrent state matrix $S_{\text{pre}}^{(l)} \in \mathbb{R}^{d_v \times d_k}$. The model then processes a new token segment $X = (x_0, x_1, \dots, x_{T-1})$.

\begin{figure*}[t]
  \centering
  \includegraphics[width=\textwidth]{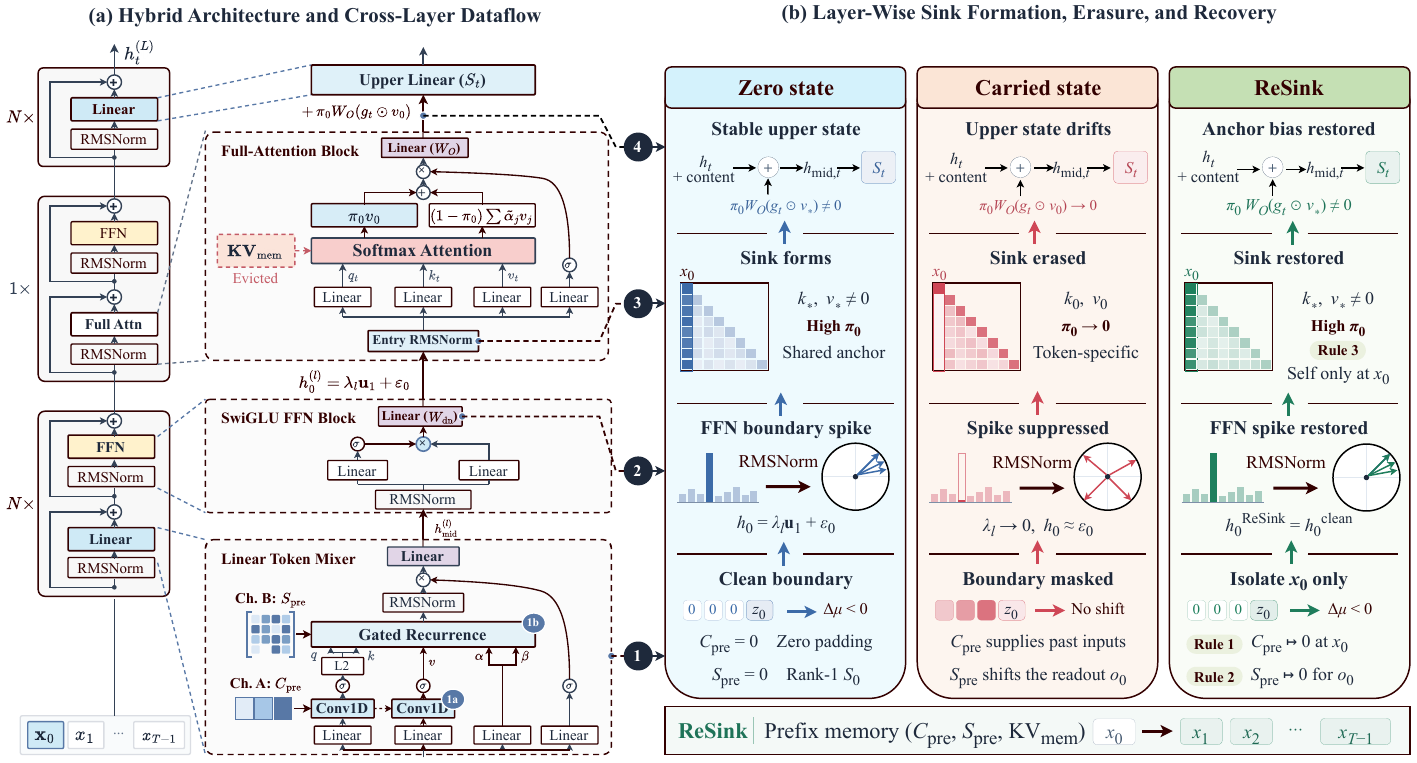}
  \vspace{-14pt}
  \caption{\textbf{Boundary-sink formation, carried-state erasure, and \textsc{ReSink} recovery in an $N$:1 hybrid architecture.} \textbf{(a)} Forward pass from lower linear and FFN blocks through full attention to upper linear layers across stages \textbf{1--4} and channels \textbf{1a--1b}. \textbf{(b)} At segment start $x_0$, a zero state triggers FFN boundary neurons to form a shared non-zero sink $(k_*, v_*)$, whereas carried prefix states mask this trigger and cause upper-state drift. \textsc{ReSink} (\textbf{Rules~1--3}) isolates only $x_0$ to restore the sink while passing prefix memory to $t \ge 1$.}
  \label{fig:arch_xray}
  \vspace{-8pt}
\end{figure*}

In the remainder of this section, we trace how a zero initial linear state generates a shared boundary sink in downstream attention (\S\ref{sec:mech_svd}), why carrying non-zero $(C_{\text{pre}}, S_{\text{pre}})$ across an eviction seam strips this sink via a dual-channel AND-gate (\S\ref{sec:mech_dual}), why zero-value virtual sinks fail to repair hybrid models (\S\ref{sec:mech_dissoc}), and how decoupling boundary formation from state propagation yields \textsc{ReSink} (\S\ref{sec:method}); Figure~\ref{fig:arch_xray} maps each stage onto the hybrid operator graph.

\subsection{State-Triggered Boundary Anchoring}
\label{sec:mech_svd}

\begin{figure*}[t]
  \centering
  \includegraphics[width=\textwidth]{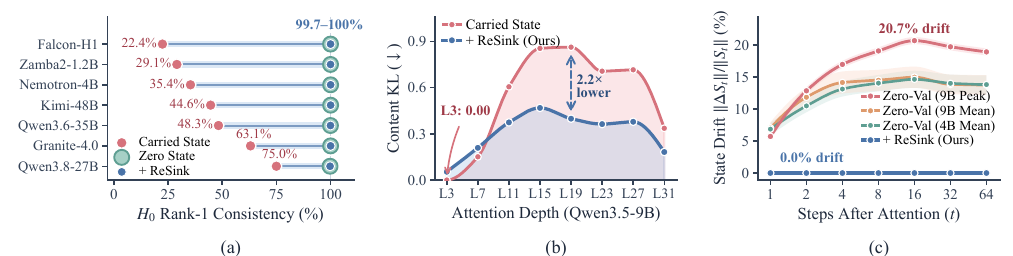}
  \vspace{-14pt}
  \caption{\textbf{Mechanistic verification of boundary anchoring, distortion cascade, and virtual-sink drift.} \textbf{(a)} Across 80 ordinary words without special tokens, zero states align $H_0$ onto a rank-1 anchor across seven hybrids; carried states collapse this alignment, and \textsc{ReSink} restores it exactly. \textbf{(b)} On Qwen3.5-9B, content-attention KL compounds from L3 to L15--L19 under carried states, and \textsc{ReSink} cuts it by $2.2\times$. \textbf{(c)} A zero-value virtual sink drives persistent drift in downstream states $S_t$, whereas \textsc{ReSink} keeps drift at zero.}
  \label{fig:mechanism}
  \vspace{-8pt}
\end{figure*}

We first analyze a clean boundary starting from zero linear state $(C_{\text{pre}}, S_{\text{pre}}) = (\mathbf{0}, \mathbf{0})$. How do diverse ordinary words at $t=0$ acquire a shared directional anchor even in positionless (NoPE) and base models with no special tokens or convolution biases (Figure~\ref{fig:mechanism}(a), Appendix Figure~\ref{fig:app_pure_mech})?

\begin{proposition}[Zero-Bias Variance Truncation Shift]
\label{prop:variance_shift}
Let token projections $\{z_{t,c}\}$ across ordinary words satisfy $\mathbb{E}[z_{t,c}]=0$, $\mathbb{E}[z_{t,c}^2]=\sigma_c^2>0$, and $\mathbb{E}[z_{p,c}z_{r,c}]=0$ for $p\neq r$. Comparing a clean boundary ($C_{\text{pre}}=\mathbf{0}$) against a dirty boundary ($C_{\text{pre}}\neq\mathbf{0}$), the pre-activation $u_{0,c}$ preserves $\mathbb{E}[u_{0,c}]=0$ but drops in second moment:
\begin{align}
  u_{0,c}^{\text{clean}} &= w_{c,0} z_{0,c} \;\Rightarrow\; \mathbb{E}\bigl[(u_{0,c}^{\text{clean}})^2\bigr] = w_{c,0}^2\sigma_c^2, \nonumber \\
  u_{0,c}^{\text{dirty}} &= w_{c,0} z_{0,c} + \sum_{m=1}^{W-1} w_{c,m} z_{-m,c} \nonumber \\
  &\Rightarrow \mathbb{E}\bigl[(u_{0,c}^{\text{dirty}})^2\bigr] = \Bigl(w_{c,0}^2 + \sum_{m=1}^{W-1} w_{c,m}^2\Bigr)\sigma_c^2.
  \label{eq:var_drop} 
\end{align}
Applying the Taylor expansion around $u=0$, $\operatorname{SiLU}(u) = u\sigma(u) = \frac{1}{2}u + \frac{1}{4}u^2 + O(u^4)$, the odd linear term cancels in expectation while the quadratic term converts this variance drop into a deterministic, word-independent shift:
\begin{align}
  \Delta \mu_c &= \mathbb{E}\bigl[\tilde{z}_{0,c}^{\text{clean}} - \tilde{z}_{0,c}^{\text{dirty}}\bigr] \nonumber \\
               &= -\frac{\sigma_c^2}{4}\sum_{m=1}^{W-1} w_{c,m}^2 + O(\sigma_c^4) < 0.
  \label{eq:taylor_shift}
\end{align}
\end{proposition}

Passing the shifted $(q_0, k_0, v_0)$ into Eq.~\eqref{eq:rec_update} under zero recurrent state ($S_{\text{pre}}=\mathbf{0}$) collapses $S_0$ to a rank-1 matrix and yields a clean readout free of historical interference:
\begin{equation}
  S_0^{\text{clean}} = \beta_0 v_0 k_0^\top \;\Rightarrow\; o_0^{\text{clean}} = \beta_0 (k_0^\top q_0)\, v_0.
  \label{eq:clean_readout}
\end{equation}
Because $(q_0, k_0, v_0)$ share the deterministic shift $\Delta\mu$, $o_0^{\text{clean}}$ injects a word-independent offset into the residual stream (Eq.~\eqref{eq:res_writeback}), activating sparse \emph{boundary-detector neurons} in downstream FFNs (Appendix~\ref{app:audit}; Table~\ref{tab:neuron_xray}).

Across ordinary words at $t=0$, these FFN neurons write a shared boundary vector along unit direction $\mathbf{u}_1 \in \mathbb{R}^D$ ($\|\mathbf{u}_1\|_2=1$) with amplitude $\lambda_l > 0$, so the hidden state entering downstream attention layer $l \in \mathcal{L}_{\text{attn}}$ decomposes as $h_0^{(l),\text{clean}} = \lambda_l \mathbf{u}_1 + \varepsilon_0$, where the token-dependent residual $\varepsilon_0 \in \mathbb{R}^D$ satisfies $\|\varepsilon_0\|_2 \ll \lambda_l$. Applying entry $\operatorname{RMSNorm}(x) = \sqrt{D}\,\gamma \odot (x / \|x\|_2)$ with learnable scale $\gamma \in \mathbb{R}^D$ and elementwise product $\odot$, factoring out $\lambda_l > 0$ cancels the amplitude and suppresses $\varepsilon_0$ into a token-independent vector $\bar{h}_*$:
\begin{align}
  \operatorname{RMSNorm}\bigl(h_0^{(l),\text{clean}}\bigr)
  &= \sqrt{D}\,\gamma \odot \frac{\mathbf{u}_1 + \lambda_l^{-1}\varepsilon_0}{\|\mathbf{u}_1 + \lambda_l^{-1}\varepsilon_0\|_2} \nonumber \\
  &\approx \sqrt{D}\,(\gamma \odot \mathbf{u}_1) \triangleq \bar{h}_*.
  \label{eq:rmsnorm_erase}
\end{align}
Projecting $\bar{h}_*$ through $(W_K, W_V)$ maps any initial word to nearly the same sink key $k_* = W_K \bar{h}_*$ (up to optional QK-Norm) and a non-zero sink value $v_* = W_V \bar{h}_* \neq \mathbf{0}$. Because Eq.~\eqref{eq:rmsnorm_erase} only requires relative dominance ($\lambda_l \gg \|\varepsilon_0\|_2$) rather than extreme activation spikes, directional sinks persist in QK-Norm and gated hybrids (Figure~\ref{fig:mechanism}(a)), while their modest early-layer value norms explain why ValueDiff~\citep{park2026valuediff} prunes token~$0$ (Table~\ref{tab:eviction}).

\subsection{How Carried States Erase the Boundary Sink}
\label{sec:mech_dual}

When historical KV is evicted while non-zero prefix states $(C_{\text{pre}}, S_{\text{pre}}) \neq (\mathbf{0}, \mathbf{0})$ are retained, evaluating Eqs.~\eqref{eq:conv_channel}--\eqref{eq:rec_update} at segment start $t=0$ exposes two coupled carry-over pathways. \textbf{Channel~A} ($C_{\text{pre}} \neq \mathbf{0}$) restores the prefix convolution taps $\sum_{m=1}^{W-1} w_{c,m} z_{-m,c}$ in Eq.~\eqref{eq:conv_channel}, eliminating the variance-truncation shift $\Delta\mu_c$ of Proposition~\ref{prop:variance_shift}. \textbf{Channel~B} ($S_{\text{pre}} \neq \mathbf{0}$) perturbs the clean readout $o_0^{\text{clean}}$ in Eq.~\eqref{eq:clean_readout} with a non-zero carry-over term:
\begin{align}
  o_0 &= \underbrace{\beta_0 (k_0^\top q_0)\, v_0}_{\text{zero-state intrinsic term}} \nonumber \\
      &\quad + \underbrace{\alpha_0 S_{\text{pre}} (I - \beta_0 k_0 k_0^\top) q_0}_{\text{cross-segment state carry-over}}.
  \label{eq:dual_readout}
\end{align}
Either non-zero pathway breaks the zero-state trigger of \S\ref{sec:mech_svd}, silencing FFN boundary neurons ($\lambda_l \to 0$), preventing downstream RMSNorm from suppressing the token-dependent residual $\varepsilon_0$, and erasing $(k_*, v_*)$ across layers.

Once stripped at shallow layers, this missing sink cascades through intermediate linear recurrences: while content-token attention distribution at shallow L3 remains initially unwarped ($0.00$ KL), residual shifts compound across depth into severe mid-to-deep attention distortion ($0.86$ KL at L15--L19), which \textsc{ReSink} cuts by $2.2\times$ (Figure~\ref{fig:mechanism}(b)). Moreover, the $2\times 2$ channel ablation in Table~\ref{tab:ablation} confirms a strict logical AND-gate: isolating only Channel~A or only Channel~B leaves boundary erasure unresolved, whereas isolating \emph{both} channels restores generation.

\subsection{Why Zero-Value Virtual Sinks Fail on Hybrids}
\label{sec:mech_dissoc}

Before modifying upstream linear layers, a natural shortcut is to patch attention directly by adding a zero-value virtual sink ($v_0 = \mathbf{0}$, akin to Softmax-1~\citep{miller2023offbyone}) to the softmax denominator, which incurs zero KV slots and zero RoPE drift. We show why this shortcut rescues pure Transformers yet fails on hybrids, establishing that both $k_*$ and the non-zero $v_*$ must be reconstructed (Appendix~\ref{app:audit}).

Inside a downstream full-attention layer $l \in \mathcal{L}_{\text{attn}}$, consider any subsequent token $t \ge 1$ whose query $q_t$ attends to the boundary entry $(k_0, v_0)$ from \S\ref{sec:mech_svd}--\ref{sec:mech_dual} and active tokens $j \in \{1,\dots,t\}$ (for $M=0$; any retained $M>0$ entries enter $B$ identically). Writing attention logits as $s_{t,j} = q_t^\top k_j / \sqrt{d_k}$, we define the boundary and content partition terms and boundary attention share:
\begin{equation}
  A = e^{s_{t,0}}, \qquad B = \sum_{j=1}^{t} e^{s_{t,j}}, \qquad \pi_0 = \frac{A}{A+B}.
  \label{eq:attn_partition}
\end{equation}
Splitting out $j=0$ from standard softmax attention yields the exact output decomposition:
\begin{align}
  y_t &= \sum_{j=0}^{t} \frac{e^{s_{t,j}}}{A+B} v_j
       = \pi_0 v_0 + (1 - \pi_0)\sum_{j=1}^{t} \tilde{\alpha}_{t,j} v_j, \nonumber \\
  \tilde{\alpha}_{t,j} &= \frac{e^{s_{t,j}}}{B}.
  \label{eq:attn_decomp}
\end{align}
Writing $W_O(g_t \odot y_t)$ (with output projection $W_O$ and optional output gate $g_t$) back into the residual stream gives:
\begin{align}
  h_{\text{mid},t}^{(l)} &= h_t^{(l)} + \underbrace{\pi_0\, W_O(g_t \odot v_0)}_{\text{boundary residual bias}} \nonumber \\
                         &\quad + (1 - \pi_0)\, W_O\Bigl(g_t \odot \sum_{j=1}^{t} \tilde{\alpha}_{t,j} v_j\Bigr),
  \label{eq:attn_residual}
\end{align}
which enters subsequent linear layers after the FFN. Equations~\eqref{eq:attn_decomp}--\eqref{eq:attn_residual} separate two failure regimes.

\paragraph{Vanilla carried-state eviction.}
Erasing $k_*$ lowers the boundary logit by $\Delta s = s_{t,0}^{\text{clean}} - s_{t,0}^{\text{dirty}} > 0$, driving the boundary share down exponentially:
\begin{equation}
  \pi_0^{\text{dirty}} = \frac{\pi_0^{\text{clean}} e^{-\Delta s}}{\pi_0^{\text{clean}} e^{-\Delta s} + (1 - \pi_0^{\text{clean}})} \;\to\; 0.
  \label{eq:sink_drop}
\end{equation}
As $\pi_0^{\text{dirty}} \to 0$, both the content scaling $(1 - \pi_0)$ and the boundary residual bias $\pi_0 W_O(g_t \odot v_*)$ disappear.

\paragraph{Zero-value virtual sinks ($v_0 = \mathbf{0}$).}
Adding a virtual logit $e^{s_{\text{sink}}}$ to the softmax denominator restores the content scaling $(1 - \pi_{\text{sink}})$ in Eq.~\eqref{eq:attn_decomp}, which suffices to recover generation on pure-attention Transformers despite omitting $v_0$. Across hybrid families, however, deleting the non-zero boundary bias $\pi_0 W_O(g_t \odot v_*)$ in Eq.~\eqref{eq:attn_residual} perturbs the residual stream entering subsequent linear layers, shifting their $(q_t, k_t, v_t)$ projections and write gates $\beta_t$ and compounding into persistent recurrent-state divergence in $S_t$ (Figure~\ref{fig:mechanism}(c), Table~\ref{tab:eviction}, and Appendix Table~\ref{tab:zero_val_probe}).

\subsection{Exact Boundary--State Decoupling (\textsc{ReSink})}
\label{sec:method}

\paragraph{Decoupling Primitive and Zero-Error Guarantee.}
\label{sec:method_algo}
Equations~\eqref{eq:dual_readout} and~\eqref{eq:attn_residual} motivate a simple remedy: decouple \emph{boundary anchoring} at $t=0$ from \emph{state propagation} at $t \ge 1$. Using only the serving engine's chunk-start index $\text{pos}_0$, \textsc{ReSink} requires no special-token matching, weight updates, or KV-layout changes. At $\text{pos}_0$ in every layer $l$, it applies three training-free rules:

\noindent\textbf{Rule~1 (Channel~A isolation).} Apply native zero left-padding ($C_{\text{pre}} \mapsto \mathbf{0}$) at $\text{pos}_0$.

\noindent\textbf{Rule~2 (Channel~B isolation).} Compute the linear readout at $\text{pos}_0$ from zero state ($S_{\text{pre}} \mapsto \mathbf{0}$),
\begin{equation}
  o_0^{\text{resink}} = \beta_0 (k_0^\top q_0)\, v_0,
  \label{eq:resink_readout}
\end{equation}
while forwarding $S_{\text{pre}}$ verbatim to $t \ge 1$ so prefix memory is preserved without injecting boundary-shifted writes.

\noindent\textbf{Rule~3 (Attention row-$0$ mask).} When $M>0$ sparse KV entries are retained, set $\text{mask}[0, :M]=\text{False}$ so $\text{pos}_0$ attends strictly to itself. All $t \ge 1$ tokens still attend to $100\%$ of $[K_{\text{mem}}, K_{0..t}]$.

\begin{proposition}[Exact Zero-Error Boundary Recovery]
\label{thm:exact}
For any hybrid sequence model with arbitrary prefix states $(C_{\text{pre}}, S_{\text{pre}})$ and retained KV cache of length $M \ge 0$, \textsc{ReSink} satisfies $\|h_0^{(l)}(\text{resink}) - h_0^{(l)}(\text{clean})\|_\infty = 0$ for every layer $l = 0, \dots, L-1$, and recovers exact pre-RoPE boundary keys and values $(k_0^{(l),\text{resink}}, v_0^{(l),\text{resink}}) = (k_0^{(l),\text{clean}}, v_0^{(l),\text{clean}})$ at every attention layer $l \in \mathcal{L}_{\text{attn}}$.
\end{proposition}
\noindent\emph{Proof sketch.} We proceed by induction on $l$ (full proof in Appendix~\ref{app:proof}). Rules~1--2 remove all dependence on $(C_{\text{pre}}, S_{\text{pre}})$ at $t=0$ in Eq.~\eqref{eq:dual_readout}. Rule~3 restricts row~$0$ to pure self-attention, whose softmax weight is identically $1$, so the attention output equals $v_0^{(l)}$ regardless of position offset under either RoPE or NoPE. Measurements across all tested hybrid families confirm exact boundary recovery.


\paragraph{Comparison Against Existing Sink Remedies.}
\label{sec:method_vs_sinklock}
Among training-free remedies, zero-value virtual sinks omit the non-zero boundary residual bias in Eq.~\eqref{eq:attn_residual} (\S\ref{sec:mech_dissoc}). Merging and calibration heuristics~\citep{yu2024act,tang2025razorattention} dilute or only rescale attention weights without restoring $(k_*, v_*)$. Sink pinning~\citep{xiao2024streamingllm,spool2026hybrid} is the strongest training-free alternative, retaining the initial token's KV entry across eviction seams. In-place reconstruction via \textsc{ReSink} improves on sink pinning in three ways. First, it incurs zero KV-slot tax, enabling pure $O(1)$ zero-KV offloading. Second, it eliminates the RoPE gap by placing $\text{pos}_0$ adjacent to active tokens, avoiding $8\text{K}$--$16\text{K}$ post-RoPE drift in serving caches (Figures~\ref{fig:teaser}(e--f) and~\ref{fig:scaling}(a)). Third, it clears evicted prefix tails from $C_{\text{pre}}$ across stacked linear layers, preventing seam contamination on NoPE hybrids (Tables~\ref{tab:eviction} and~\ref{tab:ablation}).

\paragraph{Efficient Implementation.}
\label{sec:method_triton}
Rather than splitting $t=0$ and $t \ge 1$ into two linear-attention calls, we launch the standard Flash-Linear-Attention kernel once over $[1..T-1]$ and compute $O[\text{pos}_0]$ with a lightweight Triton kernel, keeping operator latency overhead under $0.7\%$ (Appendix~\ref{app:setup}).

%% file: sections/04_eval.tex
\section{Experiments}
\label{sec:eval}

\begin{table*}[!t]
\centering
\caption{\textbf{Official LongBench QA and Code KV Eviction (1,650 Samples / Model).} Cells report \textbf{QA F1 / Code EditSim (\%)} across four eviction backbones and eight training-free sink methods: QA averages all six English QA tasks (NarrativeQA, Qasper, MultiFieldQA-en, HotpotQA, 2WikiMQA, MuSiQue; $n{=}1{,}150$), and Code evaluates RepoBench-P ($n{=}500$).}
\label{tab:eviction}
\vspace{1pt}
\scriptsize
\renewcommand{\arraystretch}{0.84}
\setlength{\tabcolsep}{4pt}
\begin{tabularx}{\textwidth}{llCCCC}
\toprule
\textbf{Model} & \textbf{Method (Extra KV)} & \textbf{0-KV} & \textbf{Window@5\%} & \textbf{ValueDiff@5\%} & \textbf{SnapKV@5\%} \\
\midrule
Qwen3.8-27B & Vanilla ($0$) & 3.13 / 43.71 & 11.43 / 47.93 & 26.85 / 56.02 & 22.20 / 56.59 \\
(GDN, RoPE) & CaM ($0$) & --- & 11.77 / 47.62 & \textbf{28.31} / 56.33 & 22.38 / 56.57 \\
 & Comp-Token ($+1$) & 3.18 / 43.81 & 11.54 / 47.82 & 26.49 / 55.84 & 21.73 / 56.67 \\
 & Zero-Val Sink ($0$) & 7.48 / 47.51 & 15.19 / 50.61 & 25.44 / 55.42 & 20.79 / 55.00 \\
 & ACT ($0$) & 15.21 / 51.14 & 19.08 / 53.16 & 24.69 / 55.28 & 21.10 / 56.48 \\
 & SinkTrack ($+1$) & 15.77 / 54.12 & \textbf{20.65} / \textbf{56.22} & 28.04 / \textbf{57.03} & 21.90 / 56.73 \\
 & StreamingLLM ($+1$) & 16.02 / 54.04 & 20.57 / 56.09 & 28.14 / 56.82 & 21.93 / \textbf{56.93} \\
\rowcolor{gray!10} \cellcolor{white} & \textbf{\textsc{ReSink}} ($0$, Ours) & \textbf{18.43} / \textbf{54.72} & 19.95 / 56.01 & 27.86 / 55.86 & \textbf{23.66} / 56.59 \\
\midrule
Qwen3.6-35B-A3B & Vanilla ($0$) & 7.73 / 40.68 & 12.31 / 44.44 & 19.70 / 51.93 & 17.67 / 52.60 \\
(GDN, RoPE, MoE) & CaM ($0$) & --- & 12.15 / 44.82 & 19.67 / 52.16 & 17.67 / 51.57 \\
 & Comp-Token ($+1$) & 7.08 / 40.53 & 12.14 / 45.30 & 18.96 / 52.06 & 18.01 / 52.32 \\
 & Zero-Val Sink ($0$) & 9.23 / 45.53 & 13.78 / 49.12 & 19.68 / 51.02 & 17.88 / 50.16 \\
 & ACT ($0$) & 15.27 / 46.96 & 15.93 / 48.97 & 20.19 / 49.41 & 18.54 / 50.90 \\
 & SinkTrack ($+1$) & 11.30 / 52.28 & 14.59 / 53.89 & 20.12 / 51.29 & 17.73 / 52.60 \\
 & StreamingLLM ($+1$) & 11.44 / 51.95 & 14.71 / 53.52 & 19.88 / 51.86 & 17.70 / 52.47 \\
\rowcolor{gray!10} \cellcolor{white} & \textbf{\textsc{ReSink}} ($0$, Ours) & \textbf{18.87} / \textbf{53.97} & \textbf{20.05} / \textbf{54.98} & \textbf{22.17} / \textbf{53.50} & \textbf{20.23} / \textbf{53.74} \\
\midrule
Kimi-Linear-48B & Vanilla ($0$) & 13.58 / 42.40 & 16.14 / 42.93 & 19.36 / 42.83 & 22.17 / 44.52 \\
(KDA, NoPE) & CaM ($0$) & --- & 15.80 / 42.98 & 19.37 / 43.27 & 21.34 / 44.15 \\
 & Comp-Token ($+1$) & 13.40 / 42.46 & 16.12 / 43.44 & 19.29 / 42.97 & 22.30 / 44.53 \\
 & Zero-Val Sink ($0$) & 19.50 / 43.95 & 21.22 / 44.04 & 25.30 / 43.59 & 22.15 / 44.50 \\
 & ACT ($0$) & 13.67 / 42.23 & 15.64 / 42.48 & 18.31 / 43.68 & 18.73 / 43.75 \\
 & SinkTrack ($+1$) & 20.51 / 44.93 & 21.19 / 44.94 & \textbf{25.75} / 44.08 & \textbf{22.72} / 44.81 \\
 & StreamingLLM ($+1$) & 19.99 / 45.00 & 20.88 / 45.01 & 25.27 / 44.50 & 22.17 / 44.52 \\
\rowcolor{gray!10} \cellcolor{white} & \textbf{\textsc{ReSink}} ($0$, Ours) & \textbf{20.58} / \textbf{45.03} & \textbf{22.35} / \textbf{45.10} & 25.37 / \textbf{44.54} & 22.50 / \textbf{45.70} \\
\midrule
Nemotron-3.5-30B & Vanilla ($0$) & 16.37 / 43.77 & 19.08 / 44.47 & 18.54 / 45.08 & 23.25 / 45.18 \\
(Mamba-2, NoPE) & CaM ($0$) & --- & 19.13 / 44.71 & 19.07 / 44.41 & 22.87 / 45.24 \\
 & Comp-Token ($+1$) & 16.46 / 43.84 & 19.47 / 44.87 & 18.70 / 44.66 & 22.95 / 45.39 \\
 & Zero-Val Sink ($0$) & 15.95 / 44.60 & 19.19 / 44.35 & 18.76 / 44.97 & 23.13 / 45.41 \\
 & ACT ($0$) & 16.37 / 43.78 & 19.08 / 44.46 & 18.54 / 45.09 & 23.25 / 45.18 \\
 & SinkTrack ($+1$) & 16.33 / 44.60 & 19.24 / 44.91 & 18.67 / 44.98 & 23.18 / 45.43 \\
 & StreamingLLM ($+1$) & 16.20 / 45.07 & 19.38 / 44.78 & 18.70 / 45.44 & 23.22 / 45.20 \\
\rowcolor{gray!10} \cellcolor{white} & \textbf{\textsc{ReSink}} ($0$, Ours) & \textbf{20.43} / \textbf{45.34} & \textbf{21.42} / \textbf{45.25} & \textbf{21.12} / \textbf{45.62} & \textbf{23.99} / \textbf{45.68} \\
\bottomrule
\end{tabularx}
\vspace{-6pt}
\end{table*}

\subsection{Experimental Setup}
\label{sec:eval_setup}

\noindent\textbf{Models and Benchmarks.}
We test five hybrid models: Qwen3.8-27B, Qwen3.6-35B-A3B~\citep{yang2024gated,qwen2025qwen3}, Kimi-Linear-48B~\citep{kimi2025linear}, Nemotron-3.5-30B~\citep{dao2024transformers,blakeman2025nemotron}, and GLM-5.3-Flash~\citep{glm5team2026glm5}, alongside pure-attention Qwen3-4B as a control.
Text evaluations use LongBench~\citep{bai2024longbench} for QA and code, while $1\text{M}$-token scaling uses PG-19~\citep{rae2020compressive} and RULER~\citep{hsieh2024ruler}.
Long-video tests run on Video-MME~\citep{fu2025videomme} and MLVU~\citep{zhou2025mlvu}; mid-CoT reasoning runs on GSM8K~\citep{cobbe2021gsm8k}, MATH-500~\citep{hendrycks2021math}, and HumanEval~\citep{chen2021humaneval}.
Each benchmark pairs its official score with the 4-gram loop rate.
Serving experiments on vLLM~\citep{kwon2023vllm} and SGLang~\citep{zheng2024sglang} record peak KV memory, latency, and valid goodput (Appendix~\ref{sec:systems}).

\noindent\textbf{Eviction Regimes and Baselines.}
Text KV eviction covers seven policies: 0-KV offloading, sliding windows, ValueDiff~\citep{park2026valuediff}, SnapKV~\citep{li2024snapkv}, TOVA~\citep{oren2024tova}, R-KV~\citep{cai2025rkv}, and H2O~\citep{zhang2023h2o}.
Dynamic sparse routing tests MoBA~\citep{lu2025moba}, NSA~\citep{yuan2025nsa}, and Top-K DSA~\citep{deepseek2025v32}, while video KV pruning tests VisCache~\citep{wang2026viscache} and InfiniPot-V~\citep{kim2025infinipotv}.
Zero-slot sink baselines are CaM~\citep{zhang2024cam}, Zero-Val Sink~\citep{miller2023offbyone}, and ACT~\citep{yu2024act}; single-slot baselines are Comp-Token~\citep{tang2025razorattention}, StreamingLLM~\citep{xiao2024streamingllm}, SinkTrack~\citep{liu2026sinktrack}, and RiRoPE-Infer~\citep{zhu2026rirope}.
Multimodal comparisons add VAR~\citep{kang2025var}, LSG~\citep{choi2026lsg}, and StreamingVLM~\citep{xu2026streamingvlm}.
Full setup details are in Appendix~\ref{app:setup}.

\subsection{KV Eviction and Zero-KV Offloading}
\label{sec:eval_evict}
\setcounter{dbltopnumber}{3}
\renewcommand{\dbltopfraction}{0.9}
\renewcommand{\textfraction}{0.08}

\begin{table}[!htb]
\centering
\caption{\textbf{Dual-Channel Ablation on LongBench-QA (F1\%, $n{=}400$).} Isolating only ShortConv (Ch.\,A) or recurrent state (Ch.\,B) fails; clearing both (\textsc{ReSink}) restores accuracy.}
\label{tab:ablation}
\vspace{1pt}
\scriptsize
\renewcommand{\arraystretch}{0.82}
\setlength{\tabcolsep}{0pt}
\begin{tabular*}{\columnwidth}{@{\extracolsep{\fill}} lcccc}
\toprule
\textbf{Model} & \textbf{Unrep.} & \textbf{Ch.\,A} & \textbf{Ch.\,B} & \textbf{\textsc{ReSink}} \\
\midrule
\multicolumn{5}{l}{\emph{(a) Pure $0$-KV Prefix Offloading}} \\
\midrule
Qwen3.8-27B & 1.53 & 2.47 & 2.20 & \textbf{31.33} \\
Qwen3.6-35B & 9.87 & 8.19 & 9.82 & \textbf{30.40} \\
Kimi-48B & 14.46 & 16.44 & 15.55 & \textbf{25.13} \\
Nemotron-30B & 23.79 & 22.02 & 24.92 & \textbf{33.37} \\
\midrule
\multicolumn{5}{l}{\emph{(b) Window@5\% KV Eviction}} \\
\midrule
Qwen3.8-27B & 12.81 & 14.58 & 12.39 & \textbf{29.32} \\
Qwen3.6-35B & 13.00 & 14.26 & 14.77 & \textbf{28.63} \\
Kimi-48B & 15.01 & 17.02 & 16.27 & \textbf{26.65} \\
Nemotron-30B & 27.32 & 27.24 & 28.03 & \textbf{32.91} \\
\bottomrule
\end{tabular*}
\vspace{-6pt}
\end{table}

\begin{table*}[t]
\centering
\caption{\textbf{Dynamic Sparse-Attention Routing on LongBench-QA ($n{=}400$, F1\%).} Boundary repair across MoBA, NSA, and Top-K DSA on four hybrid models with zero extra KV slots.}
\label{tab:sparse_sink}
\vspace{2pt}
\scriptsize
\renewcommand{\arraystretch}{0.86}
\setlength{\tabcolsep}{4pt}
\begin{tabularx}{\textwidth}{llCCC}
\toprule
\textbf{Model} & \textbf{Method} & \textbf{MoBA ($B{=}16$)} & \textbf{NSA (Val-Idx)} & \textbf{Top-K DSA} \\
\midrule
Qwen3.8-27B & Vanilla & 26.51 & 30.79 & 31.76 \\
 & \textbf{+\textsc{ReSink}} & \textbf{30.29}\rlap{\,{\tiny\textcolor{passgreen}{($\uparrow$3.78)}}} & \textbf{35.27}\rlap{\,{\tiny\textcolor{passgreen}{($\uparrow$4.48)}}} & \textbf{34.74}\rlap{\,{\tiny\textcolor{passgreen}{($\uparrow$2.98)}}} \\
\midrule
Qwen3.6-35B-A3B & Vanilla & 20.80 & 20.37 & 23.57 \\
 & \textbf{+\textsc{ReSink}} & \textbf{24.80}\rlap{\,{\tiny\textcolor{passgreen}{($\uparrow$4.00)}}} & \textbf{22.75}\rlap{\,{\tiny\textcolor{passgreen}{($\uparrow$2.38)}}} & \textbf{29.38}\rlap{\,{\tiny\textcolor{passgreen}{($\uparrow$5.81)}}} \\
\midrule
Nemotron-3.5-30B & Vanilla & 34.43 & 27.34 & 34.47 \\
 & \textbf{+\textsc{ReSink}} & \textbf{35.42}\rlap{\,{\tiny\textcolor{passgreen}{($\uparrow$0.99)}}} & \textbf{33.37}\rlap{\,{\tiny\textcolor{passgreen}{($\uparrow$6.03)}}} & \textbf{36.00}\rlap{\,{\tiny\textcolor{passgreen}{($\uparrow$1.53)}}} \\
\midrule
GLM-5.3-Flash & Vanilla & 37.05 & 33.51 & 38.58 \\
 & \textbf{+\textsc{ReSink}} & \textbf{37.07}\rlap{\,{\tiny\textcolor{passgreen}{($\uparrow$0.02)}}} & \textbf{37.53}\rlap{\,{\tiny\textcolor{passgreen}{($\uparrow$4.02)}}} & \textbf{39.36}\rlap{\,{\tiny\textcolor{passgreen}{($\uparrow$0.78)}}} \\
\bottomrule
\end{tabularx}
\vspace{-6pt}
\end{table*}

\begin{table*}[t]
\centering
\caption{\textbf{Ultra-Long Context Scaling ($4\text{K}\to 1\text{M}$ Tokens) on Qwen3.8-27B.} \textbf{(a)} Continuous PG-19 cumulative perplexity under a rolling $4\text{K}$ window ($\downarrow$); green arrows show reduction vs.\ the best baseline. \textbf{(b)} RULER $0$-KV gold NLL / loop rate ($\downarrow$), alongside $O(1)$ state compression and wakeup speedup vs.\ Full-KV.}
\label{tab:longctx_1m}
\vspace{2pt}
\scriptsize
\renewcommand{\arraystretch}{0.86}
\setlength{\tabcolsep}{4pt}
\begin{tabularx}{\textwidth}{lCCCCCC}
\toprule
\multicolumn{7}{l}{\textbf{(a) Continuous PG-19 Cumulative Perplexity (Rolling $4\text{K}$ Window, $\downarrow$)}} \\
\midrule
\textbf{Method} & \textbf{4K} & \textbf{32K} & \textbf{128K} & \textbf{256K} & \textbf{512K} & \textbf{1M} \\
\midrule
Vanilla & 11.24 & 10.87 & 15.51 & 17.49 & 20.35 & 18.66 \\
CaM & 11.24 & 10.87 & 15.49 & 17.49 & 20.35 & 18.67 \\
Comp-Token & 11.24 & 10.88 & 15.51 & 17.52 & 20.37 & 18.67 \\
Zero-Val Sink & 11.24 & 10.85 & 15.22 & 17.20 & 19.75 & 17.44 \\
StreamingLLM & 11.24 & 10.21 & 12.75 & 15.02 & 17.09 & 15.30 \\
SinkTrack & 11.24 & 10.21 & 12.75 & 15.00 & 17.08 & 15.29 \\
RiRoPE-Infer & 11.24 & \textbf{10.19} & 11.66 & 13.67 & 15.98 & 14.05 \\
\textbf{\textsc{ReSink}} & 11.24 & \textbf{10.19} & \textbf{10.81}\rlap{\,{\tiny\textcolor{passgreen}{($\downarrow$0.85)}}} & \textbf{11.75}\rlap{\,{\tiny\textcolor{passgreen}{($\downarrow$1.92)}}} & \textbf{13.10}\rlap{\,{\tiny\textcolor{passgreen}{($\downarrow$2.88)}}} & \textbf{11.40}\rlap{\,{\tiny\textcolor{passgreen}{($\downarrow$2.65)}}} \\
\bottomrule
\end{tabularx}
\vspace{4pt}

\setlength{\tabcolsep}{4pt}
\begin{tabularx}{\textwidth}{lCCCC}
\toprule
\multicolumn{5}{l}{\textbf{(b) Official 13-Task RULER $32\text{K}\to 1\text{M}$ ($n{=}3{,}380$): $0$-KV Gold NLL ($\downarrow$) / Loop\% ($\downarrow$) and $O(1)$ System Scaling}} \\
\midrule
\textbf{Method} & \textbf{32K} & \textbf{128K} & \textbf{512K} & \textbf{1M} \\
\midrule
Vanilla & 10.80 / 28.9\% & 8.72 / 55.9\% & 7.15 / 81.5\% & 7.02 / 80.3\% \\
Comp-Token & 10.76 / 29.7\% & 8.70 / 57.4\% & 7.15 / 81.9\% & 7.00 / 81.7\% \\
Zero-Val Sink & 6.49 / 25.8\% & 6.42 / 24.2\% & 6.09 / 40.8\% & 6.08 / 65.4\% \\
SinkTrack & 4.70 / 2.2\% & 4.89 / 6.2\% & 4.81 / 11.5\% & 4.79 / 11.5\% \\
StreamingLLM & 4.70 / 2.6\% & 4.88 / 5.8\% & 4.81 / 11.5\% & 4.80 / 14.4\% \\
\textbf{\textsc{ReSink}} & \textbf{3.48 / 0.1\%} & \textbf{3.54 / 0.1\%} & \textbf{3.49 / 0.0\%} & \textbf{3.48 / 0.0\%} \\
\cmidrule(lr){1-5}
\emph{State Comp.\ / Wakeup} & $29.4\times$ / $28.9\times$ & $114.8\times$ / $115.6\times$ & $456.1\times$ / $480.6\times$ & \textbf{$911.2\times$ / $964.9\times$} \\
\bottomrule
\end{tabularx}
\vspace{-7pt}
\end{table*}

\begin{figure*}[t]
  \centering
  \includegraphics[width=\textwidth]{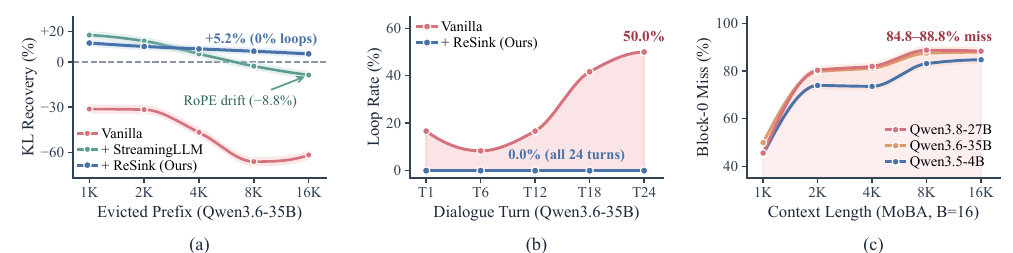}
  \vspace{-14pt}
  \caption{\textbf{Scaling Across Prefix Length, Dialogue Turns, and Routing Horizon.} \textbf{(a)} KL recovery vs.\ cold start across evicted prefix lengths on Qwen3.6-35B. \textbf{(b)} Multi-turn repetition loop rate over 24 dialogue turns on Qwen3.6-35B. \textbf{(c)} Block-0 miss rate vs.\ context length under training-free MoBA ($B{=}16$).}
  \label{fig:scaling}
  \vspace{-8pt}
\end{figure*}

Table~\ref{tab:eviction} reports six-task LongBench~\citep{bai2024longbench} QA and RepoBench-P under 0-KV and three $5\%$ eviction policies.
Zero-slot patches (CaM, Zero-Val Sink, and ACT) act only inside softmax attention, leaving the carried recurrent state intact.
That carried state suppresses sequence-start activations, so the boundary token never produces the high-norm sink key that softmax heads expect.
StreamingLLM and SinkTrack supply an external sink by pinning the first prefix token, but RoPE rotation over a long evicted prefix weakens its score against late queries.
\textsc{ReSink} instead isolates the recurrent state at the boundary, forming a fresh sink at the query start with zero extra KV slots.
On Qwen models, \textsc{ReSink} ranks first on most columns.

The gap is widest on Nemotron, where Mamba-2 layers outnumber softmax layers.
Patching sparse KV slots leaves the Mamba-2 boundary state untouched, so every softmax-only patch stalls near Vanilla.
Isolating the Mamba-2 boundary in \textsc{ReSink} beats all baselines on every QA and code column.
On Kimi, NoPE avoids positional decay on the pinned token: SinkTrack scores slightly higher on ValueDiff@5\% and SnapKV@5\% QA, while \textsc{ReSink} leads 0-KV, Window@5\%, and all code columns.
Appendix Table~\ref{tab:lb_ext3_5pct} extends this protocol to TOVA, R-KV, and H2O at $5\%$, alongside Tail-Replay comparisons in Appendix Table~\ref{tab:full_eviction_5pct}.
Those $O(L^2)$ score evictors run $1.9\times$ slower at $32\text{K}$ and naturally keep token~$0$, yet \textsc{ReSink} still leads QA on $9/12$ cells.

Sink formation requires the boundary token to reach softmax layers with a clean sequence-start state.
If either the short convolution (Channel~A) or the recurrent matrix (Channel~B) leaks prefix state into the residual stream, the token still behaves like an interior step.
In Table~\ref{tab:ablation}, isolating Channel~A alone under 0-KV gives $2.47\%$ on Qwen3.8 and Channel~B alone gives $2.20\%$; clearing both together restores $31.33\%$.
Qwen3.6, Kimi and Nemotron follow the same pattern under both 0-KV and Window@5\%.

\begin{table*}[t]
\centering
\caption{\textbf{Multimodal Long-Video and Mid-CoT KV Eviction.} \textbf{(a)} Video-MME ($n{=}2{,}700$) and MLVU ($n{=}2{,}173$) accuracy (\%) across four visual KV budgets ($10\%$ retention for Win, VisCache, and InfiniPot-V). \textbf{(b)} Mid-CoT sliding-window eviction inside native \texttt{<think>} traces on Qwen3.8-27B, reporting score (\%) / loop rate (\%, $\downarrow$).}
\label{tab:public_bench}
\label{tab:multimodal_video}
\vspace{2pt}
\scriptsize
\renewcommand{\arraystretch}{0.84}
\setlength{\tabcolsep}{3pt}
\begin{tabularx}{\textwidth}{llCCCCCCCC}
\toprule
\multicolumn{10}{l}{\textbf{(a) Multimodal Long-Video KV Eviction (Accuracy \%)}} \\
\midrule
 & & \multicolumn{4}{c}{\textbf{Video-MME ($n{=}2{,}700$)}} & \multicolumn{4}{c}{\textbf{MLVU ($n{=}2{,}173$)}} \\
\cmidrule(lr){3-6}\cmidrule(lr){7-10}
\textbf{Model} & \textbf{Method} & \textbf{0-Vis-KV} & \textbf{Win@10\%} & \textbf{VisCache} & \textbf{InfiniPot-V} & \textbf{0-Vis-KV} & \textbf{Win@10\%} & \textbf{VisCache} & \textbf{InfiniPot-V} \\
\midrule
Qwen3.8-27B & Full-KV Oracle & \multicolumn{4}{c}{62.45\%} & \multicolumn{4}{c}{67.10\%} \\
 & Vanilla & 33.78 & 50.41 & 55.78 & 57.85 & 32.07 & 56.24 & \textbf{61.90} & 62.40 \\
 & Zero-Val Sink & 45.81 & 52.19 & 55.78 & 57.74 & 53.75 & 58.68 & \textbf{61.90} & 62.45 \\
 & VAR & 33.78 & 51.00 & 56.11 & \textbf{58.18} & 32.07 & 56.19 & 61.39 & 61.62 \\
 & LSG & 33.78 & 50.63 & 55.96 & 56.85 & 32.07 & 55.73 & 61.34 & 62.04 \\
 & StreamingVLM & 51.96 & 54.33 & 55.78 & 57.71 & \textbf{58.95} & \textbf{60.42} & \textbf{61.90} & \textbf{62.59} \\
\rowcolor{gray!10} \cellcolor{white} & \textbf{\textsc{ReSink}} & \textbf{52.59} & \textbf{55.30} & \textbf{56.67} & 57.33 & 58.77 & 59.18 & 59.18 & 58.90 \\
\midrule
Qwen3.6-35B & Full-KV Oracle & \multicolumn{4}{c}{67.41\%} & \multicolumn{4}{c}{71.06\%} \\
 & Vanilla & 46.92 & 55.81 & 60.19 & 62.19 & 54.95 & 61.02 & 65.44 & 66.59 \\
 & Zero-Val Sink & 49.33 & 55.45 & 60.19 & 62.41 & 57.34 & 60.88 & 65.44 & 66.04 \\
 & VAR & 46.92 & 55.89 & 60.48 & \textbf{62.55} & 54.95 & 60.88 & \textbf{65.90} & \textbf{66.68} \\
 & LSG & 46.92 & 55.52 & 59.52 & 61.89 & 54.95 & 60.74 & 64.24 & 65.30 \\
 & StreamingVLM & 53.48 & 57.19 & 60.19 & 62.41 & 59.00 & 62.77 & 65.44 & 66.64 \\
\rowcolor{gray!10} \cellcolor{white} & \textbf{\textsc{ReSink}} & \textbf{55.85} & \textbf{59.52} & \textbf{60.63} & 61.67 & \textbf{61.30} & \textbf{63.92} & 64.57 & 64.98 \\
\bottomrule
\end{tabularx}
\vspace{4pt}

\setlength{\tabcolsep}{3pt}
\begin{tabularx}{\textwidth}{lCCCCC}
\toprule
\multicolumn{6}{l}{\textbf{(b) Reasoning-Time Mid-CoT Window Eviction (Qwen3.8-27B Native \texttt{<think>}, Score\% / Loop\%)}} \\
\midrule
\textbf{Method} & \textbf{GSM8K (Acc, $n{=}200$)} & \textbf{MATH-500 (Acc, $n{=}452$)} & \textbf{HumanEval (pass@1, $n{=}164$)} & \textbf{3-Bench Mean ($\uparrow$)} & \textbf{Avg Loop ($\downarrow$)} \\
\midrule
Vanilla & 86.00 / 4.5\% & 54.43 / 28.1\% & 61.58 / 18.9\% & 67.34 & 17.2\% \\
Zero-Val Sink & 85.50 / 1.0\% & 53.98 / 17.7\% & 64.64 / \textbf{8.5\%} & 68.04 & 9.1\% \\
StreamingLLM & 86.00 / \textbf{0.5\%} & 55.97 / 13.3\% & 70.12 / \textbf{8.5\%} & 70.70 & \textbf{7.4\%} \\
\rowcolor{gray!10} \textbf{\textsc{ReSink}} & \textbf{87.50} / 1.5\% & \textbf{58.41} / \textbf{12.8\%} & \textbf{70.73} / 13.4\% & \textbf{72.21} & 9.2\% \\
\bottomrule
\end{tabularx}
\vspace{-7pt}
\end{table*}

\subsection{Dynamic Sparse-Attention Routing}
\label{sec:eval_edge}
\label{sec:eval_confounds}

Dynamic sparse-attention routers lose the boundary sink even when the full KV cache remains in memory.
Whenever top-$k$ routing skips the initial block, softmax heads lose their sequence-start sink while carried recurrent state prevents surviving blocks from forming a new one.
Under MoBA, Block-0 miss rates climb from $45\%$--$50\%$ at $1\text{K}$ to $84.8\%$--$88.8\%$ at $16\text{K}$ (Figure~\ref{fig:scaling}(c)), so dynamic routers drop the initial sink block on nearly nine in ten long queries.
Table~\ref{tab:sparse_sink} applies training-free MoBA~\citep{lu2025moba}, NSA~\citep{yuan2025nsa}, and Top-K DSA~\citep{deepseek2025v32} routing across four hybrid models on LongBench-QA.
At the same routing budget, zero-slot \textsc{ReSink} improves all 12 model-router pairs over Vanilla, led by $+6.03$ on Nemotron under NSA, $+5.81$ on Qwen3.6 under Top-K DSA, and $+4.02$ on GLM-5.3 under NSA.

\subsection{Long-Context Scaling up to 1M Tokens}
\label{sec:eval_1m}
\label{sec:eval_scaling}

Figure~\ref{fig:scaling}(a--b) shows how boundary errors compound with prefix length and dialogue depth.
As evicted prefixes grow from $1\text{K}$ to $16\text{K}$ on Qwen3.6, RoPE decay pushes StreamingLLM KL recovery below a cold start past $4\text{K}$, whereas \textsc{ReSink} stays positive ($+5.2\%$).
Across 24 dialogue turns, unrepaired carried state drives repetition loops to $50.0\%$; \textsc{ReSink} holds $0.0\%$ on every turn.

Table~\ref{tab:longctx_1m}(a) extends this test to $1\text{M}$ tokens on PG-19~\citep{rae2020compressive} using Qwen3.8 with a rolling $4\text{K}$ KV window.
Without boundary repair, Vanilla, CaM, Comp-Token, and Zero-Val Sink climb from $11.24$ at $4\text{K}$ to $17.44$--$18.67$ perplexity at $1\text{M}$.
StreamingLLM and SinkTrack hold drift down at $32\text{K}$, but RoPE decay on the pinned initial token pushes their $1\text{M}$ perplexity to $15.30$ and $15.29$.
RiRoPE-Infer re-indexes the pinned token's RoPE phase yet still drifts to $14.05$, because carried GDN state continues to distort the local window boundary.
\textsc{ReSink} rebuilds a fresh sink at each window step with zero extra KV slots and holds $1\text{M}$ perplexity at $11.40$, close to its $4\text{K}$ value of $11.24$.

Table~\ref{tab:longctx_1m}(b) evaluates all 13 RULER~\citep{hsieh2024ruler} tasks from $32\text{K}$ to $1\text{M}$ tokens under 0-KV offloading.
While a fixed $72\text{\,MB}$ state cannot replace sparse KV for random needle lookup, it lifts 0-KV RULER-QA accuracy from $0.7\%$ under Vanilla and $7.3\%$ under StreamingLLM to $21.3\%$ with \textsc{ReSink}.
Across all 13 tasks, Vanilla, Comp-Token, and Zero-Val Sink reach $65.4\%$--$81.7\%$ loops by $1\text{M}$, and RoPE decay drives StreamingLLM and SinkTrack from $2.2\%$--$2.6\%$ at $32\text{K}$ to $14.4\%$ and $11.5\%$ at $1\text{M}$.
\textsc{ReSink} records the lowest gold NLL at every scale and holds $0.0\%$ loops at $512\text{K}$ and $1\text{M}$, while shrinking saved cache by $911.2\times$ and speeding up wakeup by $964.9\times$; Appendix Table~\ref{tab:full_longctx_1m} adds the full 6-tier SWA-2K results.

\subsection{Multimodal Long-Video and Mid-CoT Eviction}
\label{sec:public_bench}

In long-video inputs, visual tokens dominate over $90\%$ of the prefill KV cache while 3D M-RoPE amplifies positional decay on pinned initial tokens.
Table~\ref{tab:public_bench}(a) tests Video-MME and MLVU on Qwen3.8 and Qwen3.6 under 0-Vis-KV offloading and three $10\%$ visual KV policies.
Dropping all visual KV under 0-Vis-KV leaves visual history inside the fixed-size GDN state, yet carried-state sink loss pushes Qwen3.8 down to $33.78\%$ on Video-MME and $32.07\%$ on MLVU, near four-way chance.
Pure-attention VLM patches such as VAR and LSG give zero gain under 0-Vis-KV because they leave that carried GDN state untouched.
Isolating the visual-to-text boundary in \textsc{ReSink} restores $52.59\%$ and $58.77\%$ with zero visual KV slots and retains over $84\%$ of Full-KV accuracy.
On Qwen3.6, \textsc{ReSink} beats $+1$-slot StreamingVLM by $+2.3$ points on both 0-Vis-KV benchmarks and also leads both Win@10\% columns.
Under VisCache and InfiniPot-V, which already keep early visual tokens, \textsc{ReSink} edges ahead on Video-MME VisCache while trailing slightly on InfiniPot-V and MLVU.

Table~\ref{tab:public_bench}(b) tests sliding-window eviction during decoding, where early reasoning tokens are dropped mid-chain inside native \texttt{<think>} traces on Qwen3.8.
Across GSM8K, MATH-500, and HumanEval, unrepaired eviction drops mean accuracy to $67.34\%$ with a $17.2\%$ average loop rate.
Because mid-chain truncation removes the initial token while GDN state stays active, Zero-Val Sink reaches only $68.04\%$ and $+1$-slot StreamingLLM reaches $70.70\%$.
\textsc{ReSink} ranks first on all three benchmarks at $72.21\%$ mean accuracy with zero extra KV slots and cuts Vanilla's loop rate nearly in half to $9.2\%$.

%% file: sections/05_conclusion.tex
\section{Conclusion}
\label{sec:conclusion}

We analyzed why retaining valid recurrent states breaks attention sinks in hybrid language models. Upstream zero-state variance truncation creates a shared sink key and non-zero value bias that prefix carry-over strips across layers, while zero-value virtual sinks fail to restore the missing value coupling. Decoupling $t=0$ boundary formation from $t\ge 1$ state propagation yields \textsc{ReSink}, a training-free primitive with zero-error layer-wise recovery and under $0.7\%$ latency overhead. We hope \textsc{ReSink} will serve as a simple building block for decoupling recurrent and attention memory in future hybrid serving systems.

%% file: sections/appendix.tex
\appendix

\vspace*{0.4em}
\begin{center}
{\large\scshape Technical Appendix}
\end{center}
\vspace{0.6em}

\newcommand{\apptoc}[3]{%
  \noindent\textbf{#1}\quad
  \hyperref[#3]{#2}\dotfill \pageref*{#3}\par\vspace{2pt}
}
\newcommand{\apptocsub}[3]{%
  \noindent\hspace*{1.8em}\textbf{#1}\quad
  \hyperref[#3]{#2}\dotfill \pageref*{#3}\par\vspace{1.5pt}
}

\apptoc{A}{Mathematical Proofs}{app:proof}
\apptocsub{A.1}{Proof of Proposition~\ref*{prop:variance_shift} (Second-Order Variance-Truncation Shift)}{app:proof_prop}
\apptocsub{A.2}{Induction Proof of Proposition~\ref*{thm:exact} (Exact Zero-Error Boundary Recovery)}{app:proof_thm}
\vspace{3pt}
\apptoc{B}{Cross-Vendor Mechanistic Audits and Layer Probes}{app:audit}
\vspace{3pt}
\apptoc{C}{Experimental Setup and Evaluation Details}{app:setup}
\vspace{3pt}
\apptoc{D}{Extended Experimental Results}{app:tables}
\apptocsub{D.1}{Extended Eviction Backbones and Tail-Replay Comparisons}{app:full_matrices}
\apptocsub{D.2}{Complete $4\text{K}\to 1\text{M}$ Long-Context Breakdown (PG-19 and RULER)}{app:longctx}
\apptocsub{D.3}{Extended Multimodal, Mid-CoT, and Structural Stability Evaluation}{app:multimodal}
\apptocsub{D.4}{Continuous Batching and Production Engine Serving}{sec:systems}
\vspace{3pt}
\apptoc{E}{Verbatim Qualitative Case Studies}{app:cases}
\vspace{0.8em}

\section{Mathematical Proofs}
\label{app:proof}

\subsection{Proof of Proposition~\ref{prop:variance_shift} (Second-Order Variance-Truncation Shift)}
\label{app:proof_prop}
Consider channel $c$ of an unbiased causal depthwise short convolution of width $W$. Comparing a clean zero-state boundary ($C_{\text{pre}}=\mathbf{0}$) against a carried-state boundary ($C_{\text{pre}}\neq\mathbf{0}$), the pre-activation at $t=0$ is
\begin{equation}
  u_{0,c}^{\text{clean}} = w_{c,0} z_{0,c}, \qquad
  u_{0,c}^{\text{dirty}} = \sum_{m=0}^{W-1} w_{c,m} z_{-m,c}.
  \label{eq:app_conv_preact}
\end{equation}
Given $\mathbb{E}[z_{t,c}]=0$, $\mathbb{E}[z_{t,c}^2]=\sigma_c^2$, and $\mathbb{E}[z_{p,c}z_{r,c}]=0$ for $p\neq r$, linearity of expectation gives $\mathbb{E}[u_{0,c}^{\text{clean}}] = \mathbb{E}[u_{0,c}^{\text{dirty}}] = 0$, while cross-terms vanish in the second moment:
\begin{equation}
  \mathbb{E}\bigl[(u_{0,c}^{\text{clean}})^2\bigr] = w_{c,0}^2 \sigma_c^2, \qquad
  \mathbb{E}\bigl[(u_{0,c}^{\text{dirty}})^2\bigr] = \Bigl(w_{c,0}^2 + \sum_{m=1}^{W-1} w_{c,m}^2\Bigr)\sigma_c^2.
  \label{eq:app_second_moment}
\end{equation}
For $\operatorname{SiLU}(u) = u(1 + e^{-u})^{-1}$, evaluating derivatives at $u=0$ yields $\operatorname{SiLU}(0)=0$, $\operatorname{SiLU}'(0)=\frac{1}{2}$, $\operatorname{SiLU}''(0)=\frac{1}{2}$, and $\operatorname{SiLU}'''(0)=0$, giving the Taylor expansion
\begin{equation}
  \operatorname{SiLU}(u) = \frac{1}{2}u + \frac{1}{4}u^2 + O(u^4).
  \label{eq:app_silu_taylor}
\end{equation}
Substituting Eqs.~\eqref{eq:app_conv_preact}--\eqref{eq:app_second_moment} into Eq.~\eqref{eq:app_silu_taylor} and taking expectations cancels the linear term $\frac{1}{2}\mathbb{E}[u]=0$:
\begin{equation}
  \mathbb{E}\bigl[\operatorname{SiLU}(u_{0,c}^{\text{clean}}) - \operatorname{SiLU}(u_{0,c}^{\text{dirty}})\bigr] = -\frac{\sigma_c^2}{4}\sum_{m=1}^{W-1} w_{c,m}^2 + O(\sigma_c^4) < 0,
  \label{eq:app_shift_final}
\end{equation}
whenever $\sum_{m=1}^{W-1} w_{c,m}^2 > 0$, establishing Eq.~\eqref{eq:taylor_shift}. \hfill $\square$

\subsection{Induction Proof of Proposition~\ref{thm:exact} (Exact Zero-Error Boundary Recovery)}
\label{app:proof_thm}
Let $h_0^{(l)}(\text{clean})$ denote the residual stream at $\text{pos}=0$ entering layer $l$ when processing $X$ from a cold start ($(C_{\text{pre}}, S_{\text{pre}})=(\mathbf{0},\mathbf{0})$, $M=0$), and let $h_0^{(l)}(\text{resink})$ denote the corresponding vector under \textsc{ReSink} with arbitrary $(C_{\text{pre}}, S_{\text{pre}})$ and $M \ge 0$.

\noindent\textbf{Base case ($l=0$).} Token embeddings depend strictly on $x_0$, so $h_0^{(0)}(\text{resink}) = h_0^{(0)}(\text{clean})$.

\noindent\textbf{Inductive step ($l \to l+1$).} Assume $h_0^{(l)}(\text{resink}) = h_0^{(l)}(\text{clean})$.

\noindent\textbf{Case 1 (Linear / SSM / ShortConv layer $l$).} By Rule 1 (Channel A), zero left-padding ($C_{\text{pre}}^{(l)} \mapsto \mathbf{0}$) ensures that $(q_0^{(l)}, k_0^{(l)}, v_0^{(l)}, \beta_0^{(l)})$ depend only on $h_0^{(l)}$. By Rule 2 (Channel B), the boundary readout
\begin{equation}
  o_0^{(l)} = \beta_0^{(l)}\bigl((k_0^{(l)})^\top q_0^{(l)}\bigr)v_0^{(l)}
  \label{eq:app_case1_readout}
\end{equation}
(or the analogous zero-state readout in SSM and ShortConv layers) removes all dependence on $S_{\text{pre}}^{(l)}$. Since normalization, output projection, residual addition, and MLP are token-wise, $h_0^{(l+1)}(\text{resink}) = h_0^{(l+1)}(\text{clean})$.

\noindent\textbf{Case 2 (Full-Attention layer $l$).} Since $h_0^{(l)}(\text{resink}) = h_0^{(l)}(\text{clean})$, the entry RMSNorm and linear projections recover identical pre-RoPE boundary keys and values:
\begin{equation}
  \bigl(k_0^{(l),\text{resink}},\, v_0^{(l),\text{resink}}\bigr) = \bigl(k_0^{(l),\text{clean}},\, v_0^{(l),\text{clean}}\bigr).
  \label{eq:app_case2_kv}
\end{equation}
By Rule 3, $\text{mask}[0, :M]=\text{False}$, restricting $\text{pos}=0$ to self-attention over $(q_0^{(l)}, k_0^{(l)}, v_0^{(l)})$. Under RoPE, the self-attention inner product is strictly invariant to absolute position offset $p$:
\begin{equation}
  \bigl\langle R_{\theta, p}\, q_0^{(l)},\, R_{\theta, p}\, k_0^{(l)} \bigr\rangle = \bigl\langle q_0^{(l)},\, k_0^{(l)} \bigr\rangle,
  \label{eq:app_rope_inv}
\end{equation}
while under NoPE, position offsets do not enter attention. Thus the self-attention output equals $v_0^{(l)}$ identically, yielding $h_0^{(l+1)}(\text{resink}) = h_0^{(l+1)}(\text{clean})$.

By induction over all layers $l \in \{0,\dots,L-1\}$,
\begin{equation}
  \bigl\|h_0^{(l)}(\text{resink}) - h_0^{(l)}(\text{clean})\bigr\|_\infty = 0,
  \label{eq:app_thm_final}
\end{equation}
and pre-RoPE $(k_0^{(l)}, v_0^{(l)})$ match exactly at every attention layer. \hfill $\square$

\section{Cross-Vendor Mechanistic Audits and Layer Probes}
\label{app:audit}

\begin{figure*}[h]
  \centering
  \includegraphics[width=\textwidth]{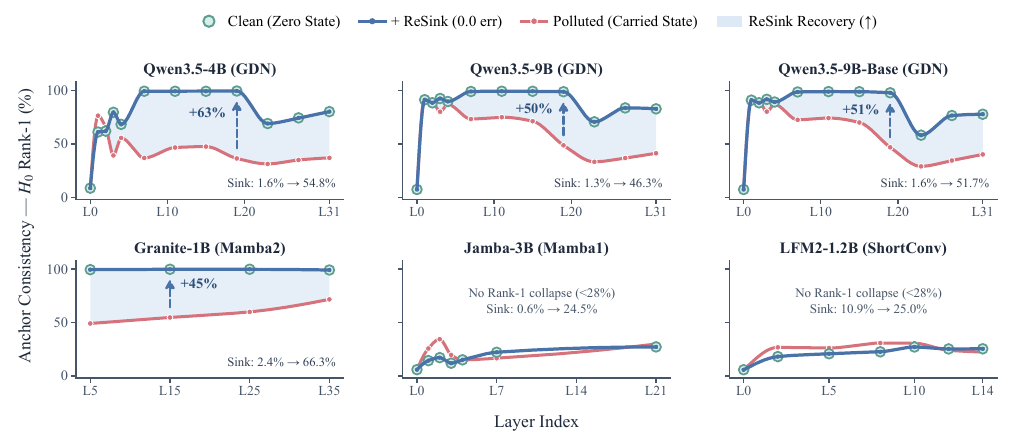}
  \vspace{-8pt}
  \caption{\textbf{Layer-Wise Pure-Word Boundary Geometry for the Six Remaining Cross-Vendor Models.} Complementing the seven architectures in Figure~\ref{fig:mechanism}(a), each panel tracks first-token hidden-state Rank-1 consistency ($H_0$ Rank-1, \%) across network layers under Clean zero state, Polluted carried prefix state, and \textsc{ReSink} (exact $0.0$ numerical error at $t{=}0$). Second-generation hybrids (Qwen3.5 GDN and Granite-1B Mamba-2) recover $+45\%$ to $+63\%$ Rank-1 consistency, whereas Mamba-1 (Jamba-3B) and pure short-convolution (LFM2-1.2B) controls stay below $28\%$ Rank-1 while still recovering boundary sink attention probability (annotated in each panel).}
  \label{fig:app_pure_mech}
\end{figure*}

Across 8 vendors and 13 models evaluated on $N=64$--$80$ raw ordinary English word cuts (zero special tokens), Figure~\ref{fig:mechanism}(a) plots seven primary hybrids and Figure~\ref{fig:app_pure_mech} reports the layer-by-layer trajectories for the six remaining models:
\begin{itemize}
  \setlength{\itemsep}{2pt}\setlength{\parskip}{0pt}\setlength{\parsep}{0pt}
  \item \textbf{Kimi-Linear-48B-A3B} (Moonshot)~\citep{kimi2025linear}: 27-layer hybrid combining 3-convolution KDA with NoPE MLA and 256-expert MoE (Figure~\ref{fig:mechanism}(a)).
  \item \textbf{Nemotron-H-4B-Base} (NVIDIA)~\citep{blakeman2025nemotron}: 52-layer Base hybrid combining Mamba-2~\citep{dao2024transformers} with NoPE GQA (Figure~\ref{fig:mechanism}(a)).
  \item \textbf{Falcon-H1-1.5B} (TII)~\citep{zuo2025falcon}: 36-layer parallel Mamba-2 and RoPE attention hybrid (Figure~\ref{fig:mechanism}(a)).
  \item \textbf{Granite-4.0-H-350M / 1B} (IBM): 32-layer and 40-layer Mamba-2~\citep{dao2024transformers} plus NoPE GQA hybrids (Figure~\ref{fig:mechanism}(a) and Figure~\ref{fig:app_pure_mech}).
  \item \textbf{Zamba2-1.2B} (Zyphra)~\citep{glorioso2024zamba2}: Mamba-2 backbone interleaved with shared RoPE attention blocks and LoRA adapters (Figure~\ref{fig:mechanism}(a)).
  \item \textbf{Qwen3.5-4B / 9B / 9B-Base, Qwen3.6-35B-A3B, and Qwen3.8-27B} (Alibaba)~\citep{qwen2025qwen3,yang2024gated,qiu2025gated}: 32-layer (Qwen3.5), 40-layer 256-expert MoE (Qwen3.6), and 64-layer (Qwen3.8) Gated DeltaNet plus Gated RoPE attention hybrids (Figure~\ref{fig:mechanism}(a) and Figure~\ref{fig:app_pure_mech}).
  \item \textbf{Jamba-Reasoning-3B} (AI21)~\citep{lieber2024jamba}: Mamba-1 (S6) plus QK-Norm attention and MoE control (Figure~\ref{fig:app_pure_mech}).
  \item \textbf{LFM2-1.2B} (LiquidAI): 16-layer pure 3-tap ShortConv control with zero recurrent state ($S\equiv 0$; Figure~\ref{fig:app_pure_mech}).
\end{itemize}
Table~\ref{tab:neuron_xray} dissects the FFN boundary-detector neurons behind this anchor. To test whether a zero-value virtual sink can replace the missing boundary value, Table~\ref{tab:zero_val_probe} runs a controlled probe on eight HotpotQA slices, each with a 256-token evicted prefix and a $T=64$ continuation. At every full-attention layer, we zero only $v_0$ while holding $k_*$ and $\pi_0$ fixed, and compare against the identical forward pass with non-zero $v_0$. We report relative $L_2$ error for attention outputs $\Delta\text{Attn}$, post-attention residuals $\Delta h_{\text{mid}}$, and next-layer linear projections $(q_t, k_t, v_t)$; mean absolute difference for the write and decay gates $|\Delta\beta_t|$ and $|\Delta\alpha_t|$; and relative Frobenius norm for the recurrent state $S_t$ at $t \in \{1, 16, 63\}$. On pure-attention Qwen3-4B, single-layer shifts are large, yet no downstream linear layer accumulates them. This explains why a scalar zero-value virtual sink works on sparse pure-attention models such as DeepSeek-V4-Flash. On hybrids such as Kimi-Linear-48B-A3B and Qwen3.5, carried states strip the endogenous anchor, dropping Kimi-Linear's sink probability from $96.6\%$ to $3.7\%$ before \textsc{ReSink} restores $99.5\%$ at $0.0$ boundary error, and zeroing $v_0$ drives persistent drift in $S_t$.

\begin{table*}[h]
\centering
\caption{\textbf{Layer-Interior FFN Boundary-Neuron Dissection ($N=64$ Distinct Ordinary English Words, Zero Special Tokens).} A single specialized FFN neuron accounts for up to $97.8\%$ of the entire layer's boundary shift under clean zero state yet turns off under prefix state carry-over and on interior tokens.}
\label{tab:neuron_xray}
\vspace{4pt}
\scriptsize
\setlength{\tabcolsep}{0pt}
\begin{tabular*}{\textwidth}{@{\extracolsep{\fill}} llccccc}
\toprule
\textbf{Model \& Layer} & \textbf{Top Neuron} & \textbf{Clean ($t=0$)} & \textbf{Polluted ($t=0$)} & \textbf{Interior ($t=24$)} & \textbf{Share of $\Delta\text{FFN}$} & \textbf{$\cos(\text{sign}(a)\mathbf{d}_{j^*}, \mathbf{u}_1)$} \\
\midrule
Qwen3.5-4B L6 ($M=9{,}728$) & Neuron \texttt{\#188} & $-66.64 \pm 1.96$ & $-0.086$ & $-0.078$ & \textbf{97.8\%} ($22.90 / 23.41$) & \textbf{0.9942} \\
Falcon-H1-1.5B L3 & Neuron \texttt{\#4452} & $+6323.0$ & $+0.621$ & $+254.2$ & Dominant spike ($L_2\!: 90\to 2742$) & \textbf{0.9903} \\
\bottomrule
\end{tabular*}
\end{table*}

\begin{table*}[h]
\centering
\caption{\textbf{Layer-Wise Zero-Value Virtual Sink ($v_0=\mathbf{0}$) Coupling Probe (HotpotQA, $n{=}8$, $0$-KV, $T{=}64$).} Zeroing only $v_0$ shifts attention outputs and residuals in both model families relative to the identical forward pass with non-zero $v_0$. In hybrids, these residual shifts enter the next linear layer and accumulate into persistent drift in $S_t$ through $t=63$.}
\label{tab:zero_val_probe}
\vspace{4pt}
\scriptsize
\setlength{\tabcolsep}{0pt}
\begin{tabular*}{\textwidth}{@{\extracolsep{\fill}} lcccccccc}
\toprule
\textbf{Model (Type)} & \textbf{$\Delta\text{Attn}$ (Mean/Max)} & \textbf{$\Delta h_{\text{mid}}$ (Mean/Max)} & \textbf{Next $\Delta(q,k,v)$} & \textbf{$|\Delta\beta_t|$ (Mean/Max)} & \textbf{$|\Delta\alpha_t|$ (Mean/Max)} & \textbf{$S_t$ ($t{=}1$)} & \textbf{$S_t$ ($t{=}16$)} & \textbf{$S_t$ ($t{=}63$)} \\
\midrule
Qwen3-4B (Pure Attn) & 77.31 / 95.92\% & 64.51 / 101.39\% & --- & --- & --- & --- & --- & --- \\
Qwen3.5-4B (Hybrid) & 39.84 / 59.55\% & 19.98 / 25.41\% & 15.5 / 16.0 / 15.8\% & 0.0309 / 0.0478 & 0.0088 / 0.0144 & 6.85\% & 14.62\% & 13.80\% \\
Qwen3.5-9B (Hybrid) & 36.14 / 55.57\% & 15.04 / 20.81\% & 13.5 / 14.7 / 15.3\% & 0.0305 / 0.0549 & 0.0088 / 0.0163 & 7.03\% & 14.95\% & 13.74\% \\
\bottomrule
\end{tabular*}
\end{table*}

\section{Experimental Setup and Evaluation Details}
\label{app:setup}

\noindent\textbf{Model Specifications.} Our main benchmarks cover five flagship hybrids from four vendors: Qwen3.8-27B (64L Gated DeltaNet + Gated RoPE Attention) and Qwen3.6-35B-A3B (40L GDN + 256-expert MoE + Gated RoPE Attention)~\citep{qwen2025qwen3,yang2024gated}, Kimi-Linear-48B-A3B (27L 3-Conv KDA + NoPE MLA, 256-expert MoE)~\citep{kimi2025linear}, Nemotron-3.5-30B (52L Mamba-2 + NoPE GQA)~\citep{blakeman2025nemotron}, and GLM-5.3-Flash (47L DSA/Linear + NoPE MLA)~\citep{glm5team2026glm5}. Smaller-scale, edge, and pure-attention controls include Qwen3.5-2B/4B/9B/27B, Qwen3-4B/30B, DeepSeek-V4-Flash, and the 13 cross-vendor architectures listed in Appendix~\ref{app:audit}.

\vspace{3pt}
\noindent\textbf{Benchmarks and Decoding Protocol.} All evaluations use deterministic greedy decoding at \texttt{temperature = 0}. Main-body Table~\ref{tab:eviction} evaluates all six official English LongBench~\citep{bai2024longbench} QA tasks (NarrativeQA, Qasper, HotpotQA, 2WikiMQA, and MuSiQue at $n{=}200$ each, plus MultiFieldQA-en at $n{=}150$, totaling $1{,}150$ QA items) alongside RepoBench-P ($n{=}500$, official Edit Similarity), for $1{,}650$ samples per model. Ultra-long scaling uses continuous clean-prose PG-19~\citep{rae2020compressive} from $4\text{K}$ to $1\text{M}$ with a rolling $4\text{K}$ window, and all 13 official RULER~\citep{hsieh2024ruler} tasks from $32\text{K}$ to $1\text{M}$ ($56$ samples/task at $32\text{K}$--$256\text{K}$, $20$ at $512\text{K}$, and $16$ at $1\text{M}$, totaling $3{,}380$ samples) under both 0-KV and SWA-2K. Multimodal video benchmarks use official Video-MME~\citep{fu2025videomme} ($n{=}2{,}700$, 900 per Short/Medium/Long tier) and MLVU~\citep{zhou2025mlvu} ($n{=}2{,}173$). Mid-CoT eviction evaluates GSM8K~\citep{cobbe2021gsm8k} ($n{=}200$), MATH-500~\citep{hendrycks2021math} ($n{=}452$), and full executable HumanEval~\citep{chen2021humaneval} ($n{=}164$, sandboxed pass@1).

\vspace{3pt}
\noindent\textbf{Degenerate Repetition Loop Rate.} For any generated sequence of at least $16$ tokens, let $r_4 = |\operatorname{set}(\text{4-grams})| / |\text{4-grams}|$ denote its unique 4-gram ratio. We flag a generation as a degenerate repetition loop if $r_4 < 0.55$, or if generation stops without an end-of-sequence token (\texttt{stop\_reason != eos}) and $r_4 < 0.72$.

\vspace{3pt}
\noindent\textbf{KL Recovery \%.} For the additional LoCoMo+DocQA+Needle comparison in Table~\ref{tab:full_eviction_5pct}, we report
\begin{equation}
  \text{KL Recovery} = 100 \times \left(1 - \frac{D_{\text{KL}}(p_{\text{full}} \| p_{\text{evict}})}{D_{\text{KL}}(p_{\text{full}} \| p_{\text{no-ctx}})}\right),
  \label{eq:app_kl_rec}
\end{equation}
where $p_{\text{full}}$ and $p_{\text{no-ctx}}$ are the full-KV and context-free next-token distributions. Higher values are better, and negative values indicate larger divergence than dropping the prefix altogether.

\vspace{3pt}
\noindent\textbf{Serving Environment and Kernel Implementation.} Splitting $t=0$ and $t \ge 1$ into two Flash-Linear-Attention (FLA) calls incurs $17.0\%$--$28.7\%$ operator latency overhead. Instead, our runtime hook launches the standard FLA chunk kernel once over $[1..T-1]$ from $S_{\text{pre}}$ and computes the single-token rank-1 readout $O[\text{pos}_0]$ via a lightweight $(B,H)$-grid Triton kernel, keeping latency overhead under $0.7\%$ (and running up to $3.09\%$ faster at $B=64$ by avoiding prefix-buffer concatenation). Production serving experiments run on unmodified vLLM 0.29.0~\citep{kwon2023vllm} and SGLang 0.5.16~\citep{zheng2024sglang} without modifying model weights or paged-cache layouts.

\section{Extended Experimental Results}
\label{app:tables}

\subsection{Extended Eviction Backbones and Tail-Replay Comparisons}
\label{app:full_matrices}

Complementing main-body Table~\ref{tab:eviction}, Table~\ref{tab:lb_ext3_5pct} extends the same $1{,}650$-sample official LongBench protocol to the three remaining $5\%$ attention-score evictors, TOVA, R-KV, and H2O, completing the seven-backbone sweep. Because these score-based evictors accumulate explicit $O(L^2)$ attention scores, their 32K prefill-and-evict latency exceeds $7.2\text{\,s}$ on $2\times$H800, making them costly to deploy. Pairing \textsc{ReSink} with simpler, FlashAttention-friendly policies in Table~\ref{tab:eviction} matches or outperforms them: on Qwen3.6-35B, \textsc{ReSink} with pure 0-KV or Window@5\% already beats Vanilla TOVA and R-KV, and on Qwen3.8-27B, \textsc{ReSink} with SnapKV@5\% exceeds both without quadratic score tracking. Even on these score-based evictors themselves, zero-slot \textsc{ReSink} still ranks first on 9 of 12 QA columns in Table~\ref{tab:lb_ext3_5pct}.

Table~\ref{tab:full_eviction_5pct} adds a Window@5\% comparison on LoCoMo+DocQA+Needle against hybrid Tail-Replay~\citep{tailreplay2026} and 4-sink in-cache RoPE-reindexed StreamingLLM~\citep{xiao2024streamingllm}. Tail-Replay replays the prefix tail to approximate $S_{\text{pre}}$ for prefix caching, but under KV eviction it discards early prefix memory while still passing a non-zero boundary state.

\begin{table*}[h]
\centering
\caption{\textbf{Extended Official LongBench Four-Model Sweep on Attention-Score Evictors (1,650 Samples/Model).}}
\label{tab:lb_ext3_5pct}
\vspace{2pt}
\scriptsize
\renewcommand{\arraystretch}{0.82}
\setlength{\tabcolsep}{4pt}
\begin{tabularx}{\textwidth}{llCCC}
\toprule
\textbf{Model} & \textbf{Method} & \textbf{TOVA@5\%} & \textbf{R-KV@5\%} & \textbf{H2O@5\%} \\
\emph{32K Efficiency} & \emph{Latency / Cache (Qwen3.8)} & \emph{7.28\,s / 249\,MB} & \emph{7.49\,s / 249\,MB} & \emph{7.21\,s / 249\,MB} \\
\midrule
Qwen3.8-27B & Vanilla & 21.13 / 56.17 & 20.30 / 56.87 & 30.03 / 56.92 \\
(GDN, RoPE) & CaM & 21.56 / 56.22 & 20.57 / 56.67 & 30.23 / 56.67 \\
 & Comp-Token & 20.97 / 55.80 & 19.84 / 56.86 & 29.93 / 56.89 \\
 & Zero-Val Sink & 19.36 / 55.93 & 19.63 / 54.10 & 29.11 / \textbf{57.01} \\
 & ACT & 19.97 / 55.37 & 19.41 / 56.43 & 27.56 / 56.11 \\
 & SinkTrack & 21.09 / 56.20 & 21.18 / 56.43 & 29.74 / 56.71 \\
 & StreamingLLM & 21.31 / 55.95 & 20.48 / \textbf{56.93} & 30.02 / 56.87 \\
\rowcolor{gray!10} \cellcolor{white} & \textbf{\textsc{ReSink}} & \textbf{21.92} / \textbf{56.63} & \textbf{21.55} / 56.72 & \textbf{30.77} / 56.71 \\
\midrule
Qwen3.6-35B-A3B & Vanilla & 17.18 / 52.55 & 16.83 / 52.15 & 27.38 / 52.21 \\
(GDN, RoPE, MoE) & CaM & 17.17 / 51.80 & 17.01 / 52.03 & \textbf{27.64} / 51.71 \\
 & Comp-Token & 16.85 / 52.29 & 17.18 / 51.80 & 27.18 / 52.00 \\
 & Zero-Val Sink & 16.84 / 51.78 & 17.21 / 49.46 & 27.15 / 51.78 \\
 & ACT & 18.63 / 51.09 & 18.01 / 51.17 & 26.51 / 51.20 \\
 & SinkTrack & 17.31 / \textbf{53.35} & 16.89 / 52.40 & 27.42 / \textbf{53.12} \\
 & StreamingLLM & 17.34 / 52.50 & 16.89 / 52.10 & 27.38 / 52.22 \\
\rowcolor{gray!10} \cellcolor{white} & \textbf{\textsc{ReSink}} & \textbf{19.59} / 53.02 & \textbf{18.08} / \textbf{54.32} & 27.44 / 52.52 \\
\midrule
Kimi-Linear-48B & Vanilla & 22.17 / 45.03 & 25.28 / \textbf{45.99} & 28.57 / 44.45 \\
(KDA, NoPE) & CaM & 20.99 / 44.43 & 24.49 / 44.48 & 28.30 / 43.78 \\
 & Comp-Token & 22.25 / 45.45 & 25.42 / 45.50 & 28.35 / 44.55 \\
 & Zero-Val Sink & 21.50 / 43.91 & 24.38 / 44.13 & 28.56 / 43.23 \\
 & ACT & 19.45 / 44.19 & 22.66 / 43.45 & 25.25 / 42.84 \\
 & SinkTrack & \textbf{23.02} / \textbf{45.72} & \textbf{25.84} / 45.95 & 28.85 / \textbf{44.56} \\
 & StreamingLLM & 22.17 / 45.03 & 25.28 / \textbf{45.99} & 28.57 / 44.45 \\
\rowcolor{gray!10} \cellcolor{white} & \textbf{\textsc{ReSink}} & 21.97 / 45.66 & 25.25 / 45.76 & \textbf{29.04} / 44.07 \\
\midrule
Nemotron-3.5-30B & Vanilla & 22.71 / 45.92 & 21.80 / 46.19 & 26.89 / 46.45 \\
(Mamba-2, NoPE) & CaM & 22.47 / \textbf{46.41} & 21.58 / 45.55 & 26.78 / 45.79 \\
 & Comp-Token & 23.15 / 46.10 & 21.84 / 46.07 & 26.37 / \textbf{46.52} \\
 & Zero-Val Sink & 22.65 / 45.94 & 21.26 / 45.89 & 26.64 / 46.05 \\
 & ACT & 22.75 / 45.56 & 22.05 / 45.68 & 26.71 / 45.61 \\
 & SinkTrack & 23.20 / 46.40 & 21.70 / 45.71 & 26.71 / 46.40 \\
 & StreamingLLM & 23.04 / 46.11 & 21.80 / 46.03 & 26.60 / 46.45 \\
\rowcolor{gray!10} \cellcolor{white} & \textbf{\textsc{ReSink}} & \textbf{23.37} / 45.86 & \textbf{22.52} / \textbf{46.86} & \textbf{27.19} / 46.04 \\
\bottomrule
\end{tabularx}
\end{table*}

\begin{table}[!htbp]
\centering
\caption{\textbf{Direct Comparison Against Hybrid Tail-Replay and In-Cache RoPE-Reindexed Baselines (Window@5\%, KL Recovery \% / QA F1 \%).} Evaluated across five flagship hybrid models on LoCoMo+DocQA+Needle.}
\label{tab:full_eviction_5pct}
\vspace{2pt}
\scriptsize
\setlength{\tabcolsep}{4pt}
\begin{tabularx}{\textwidth}{lCCCCC}
\toprule
\textbf{Method} & \textbf{Qwen3.6-35B} & \textbf{Qwen3.8-27B} & \textbf{Kimi-Linear-48B} & \textbf{Nemotron-3.5-30B} & \textbf{GLM-5.3-Flash} \\
\midrule
Vanilla & $-37.1$/\textbf{12.8} & $-47.9$/8.7 & $-13.4$/11.7 & $+11.2$/15.6 & $-32.8$/10.2 \\
Tail-Replay ($5\%$) & $+1.4$/9.4 & $+3.1$/9.0 & $-12.4$/10.2 & $-5.8$/13.7 & $-11.5$/11.4 \\
Tail-Replay ($10\%$) & $-3.7$/9.1 & $-2.6$/9.7 & $-13.1$/11.1 & $-2.7$/13.3 & $-16.2$/10.6 \\
RoPE-Reidx SL4 & $\mathbf{+24.6}$/8.5 & $\mathbf{+19.7}$/10.2 & NoPE & NoPE & NoPE \\
\rowcolor{gray!10}\textbf{+\textsc{ReSink}} & $+6.4$/9.2 & $+19.1$/\textbf{10.9} & $\mathbf{+5.0}$/\textbf{12.4} & $\mathbf{+12.1}$/\textbf{17.4} & $\mathbf{+14.2}$/\textbf{13.9} \\
\bottomrule
\end{tabularx}
\end{table}

\subsection{Complete $4\text{K}\to 1\text{M}$ Long-Context Breakdown (PG-19 and RULER)}
\label{app:longctx}

Table~\ref{tab:full_longctx_1m} expands main-body Table~\ref{tab:longctx_1m} on Qwen3.8-27B to all eight PG-19 checkpoints from $4\text{K}$ to $1\text{M}$ and all six tiers of the 13-task RULER suite ($n{=}3{,}380$) under both 0-KV offloading and a $2\text{K}$ sliding window (SWA-2K).

\begin{table}[!htbp]
\centering
\caption{\textbf{Complete $4\text{K}\to 1\text{M}$ PG-19 Streaming Perplexity and Full 6-Tier Official 13-Task RULER Breakdown on Qwen3.8-27B.}}
\label{tab:full_longctx_1m}
\vspace{1pt}
\scriptsize
\renewcommand{\arraystretch}{0.80}
\setlength{\tabcolsep}{4pt}
\begin{tabularx}{\textwidth}{lCCCCCCCC}
\toprule
\multicolumn{9}{l}{\textbf{(a) Continuous PG-19 Streaming Perplexity on Qwen3.8-27B (Rolling $4\text{K}$ Window, $\downarrow$)}} \\
\midrule
\textbf{Method} & \textbf{4K} & \textbf{16K} & \textbf{32K} & \textbf{64K} & \textbf{128K} & \textbf{256K} & \textbf{512K} & \textbf{1M} \\
\midrule
Vanilla & 11.24 & 10.26 & 10.87 & 13.49 & 15.51 & 17.49 & 20.35 & 18.66 \\
Conv-Reset & 11.24 & 10.29 & 10.90 & 13.60 & 15.59 & 17.53 & 20.00 & 18.06 \\
Comp-Token & 11.24 & 10.27 & 10.88 & 13.50 & 15.51 & 17.52 & 20.37 & 18.67 \\
Zero-Val Sink & 11.24 & 10.25 & 10.85 & 13.39 & 15.22 & 17.20 & 19.75 & 17.44 \\
CaM & 11.24 & 10.26 & 10.87 & 13.48 & 15.49 & 17.49 & 20.35 & 18.67 \\
StreamingLLM & 11.24 & 10.15 & 10.21 & 11.20 & 12.75 & 15.02 & 17.09 & 15.30 \\
SinkTrack & 11.24 & 10.15 & 10.21 & 11.20 & 12.75 & 15.00 & 17.08 & 15.29 \\
RiRoPE-Infer ($+1$) & 11.24 & 10.15 & \textbf{10.19} & 10.71 & 11.66 & 13.67 & 15.98 & 14.05 \\
RiRoPE-Infer ($+4$) & 11.24 & \textbf{10.14} & \textbf{10.19} & 10.61 & 11.17 & 12.68 & 14.56 & 12.78 \\
\rowcolor{gray!10}\textbf{\textsc{ReSink}} & 11.24 & 10.17 & \textbf{10.19} & \textbf{10.53} & \textbf{10.81} & \textbf{11.75} & \textbf{13.10} & \textbf{11.40} \\
\bottomrule
\end{tabularx}
\vspace{3pt}

\setlength{\tabcolsep}{4pt}
\begin{tabularx}{\textwidth}{lCCCCCC}
\toprule
\multicolumn{7}{l}{\textbf{(b) Official 13-Task RULER $32\text{K}\to 1\text{M}$ Under $0$-KV Offloading ($n{=}3{,}380$, Gold NLL / Loop\%, $\downarrow$)}} \\
\midrule
\textbf{Method} & \textbf{32K} & \textbf{64K} & \textbf{128K} & \textbf{256K} & \textbf{512K} & \textbf{1M} \\
\midrule
Vanilla & 10.80 / 28.9\% & 11.50 / 31.9\% & 8.72 / 55.9\% & 7.07 / 82.4\% & 7.15 / 81.5\% & 7.02 / 80.3\% \\
Conv-Reset & 9.64 / 32.3\% & 10.35 / 34.6\% & 8.23 / 53.9\% & 6.87 / 76.2\% & 7.00 / 75.4\% & 6.78 / 72.1\% \\
Comp-Token & 10.76 / 29.7\% & 11.47 / 32.4\% & 8.70 / 57.4\% & 7.05 / 80.5\% & 7.15 / 81.9\% & 7.00 / 81.7\% \\
Zero-Val Sink & 6.49 / 25.8\% & 7.03 / 22.1\% & 6.42 / 24.2\% & 5.74 / 23.9\% & 6.09 / 40.8\% & 6.08 / 65.4\% \\
ACT & 4.04 / 3.7\% & 4.12 / 2.9\% & 4.18 / 3.6\% & 4.28 / 5.6\% & 4.24 / 12.3\% & 4.18 / 5.8\% \\
SinkTrack & 4.70 / 2.2\% & 4.56 / 2.8\% & 4.89 / 6.2\% & 4.85 / 7.4\% & 4.81 / 11.5\% & 4.79 / 11.5\% \\
StreamingLLM & 4.70 / 2.6\% & 4.56 / 3.9\% & 4.88 / 5.8\% & 4.85 / 6.9\% & 4.81 / 11.5\% & 4.80 / 14.4\% \\
\rowcolor{gray!10}\textbf{\textsc{ReSink}} & \textbf{3.48 / 0.1\%} & \textbf{3.50 / 0.3\%} & \textbf{3.54 / 0.1\%} & \textbf{3.60 / 0.1\%} & \textbf{3.49 / 0.0\%} & \textbf{3.48 / 0.0\%} \\
\bottomrule
\end{tabularx}
\vspace{3pt}

\setlength{\tabcolsep}{4pt}
\begin{tabularx}{\textwidth}{lCCCCCC}
\toprule
\multicolumn{7}{l}{\textbf{(c) Official 13-Task RULER $32\text{K}\to 1\text{M}$ Under SWA-2K ($n{=}3{,}380$, Gold NLL / Loop\%, $\downarrow$)}} \\
\midrule
\textbf{Method} & \textbf{32K} & \textbf{64K} & \textbf{128K} & \textbf{256K} & \textbf{512K} & \textbf{1M} \\
\midrule
Vanilla & 4.66 / 12.2\% & 4.62 / 9.6\% & 4.68 / 9.6\% & 4.73 / 3.9\% & 4.80 / 3.5\% & 4.85 / 3.4\% \\
Conv-Reset & 4.62 / 11.0\% & 4.57 / 12.1\% & 4.61 / 9.8\% & 4.67 / 3.0\% & 4.73 / 3.1\% & 4.76 / 1.9\% \\
Comp-Token & 4.66 / 11.8\% & 4.62 / 10.3\% & 4.68 / 10.4\% & 4.73 / 4.3\% & 4.80 / 4.2\% & 4.86 / 3.4\% \\
Zero-Val Sink & 4.31 / 1.6\% & 4.34 / 1.4\% & 4.57 / 4.8\% & 4.56 / 6.5\% & 4.70 / 7.3\% & 4.67 / 7.2\% \\
ACT & 3.80 / 2.2\% & 3.89 / 1.0\% & 3.93 / 3.0\% & 4.06 / 2.6\% & 3.90 / 3.9\% & 3.95 / 3.9\% \\
SinkTrack & 4.25 / \textbf{0.3\%} & 4.12 / 0.7\% & 4.24 / 1.2\% & 4.35 / 1.5\% & 4.03 / 1.9\% & 3.98 / 3.9\% \\
StreamingLLM & 4.24 / \textbf{0.3\%} & 4.12 / 0.8\% & 4.23 / 1.2\% & 4.35 / 1.4\% & 4.03 / 1.5\% & 3.97 / 4.3\% \\
\rowcolor{gray!10}\textbf{\textsc{ReSink}} & \textbf{3.56 / 0.3\%} & \textbf{3.58 / 0.3\%} & \textbf{3.62 / 0.1\%} & \textbf{3.71 / 0.3\%} & \textbf{3.58 / 1.1\%} & \textbf{3.62 / 0.0\%} \\
\bottomrule
\end{tabularx}
\end{table}

\subsection{Extended Multimodal, Mid-CoT, and Structural Stability Evaluation}
\label{app:multimodal}

Table~\ref{tab:full_public_bench} breaks down the official Video-MME results in main-body Table~\ref{tab:multimodal_video}(a) by Short, Medium, and Long video duration, and reports full Mid-CoT eviction metrics including \texttt{</think>} closure rates on GSM8K, MATH-500, and HumanEval. Table~\ref{tab:edge} reports structural generation stability across SWE command synthesis, unconstrained 4-key raw JSON generation, and long-chain \texttt{<think>} reasoning under KV truncation.

\begin{table}[!htbp]
\centering
\caption{\textbf{Extended Video-MME Duration Breakdown and Full-Scale Mid-CoT Eviction Metrics.}}
\label{tab:full_public_bench}
\vspace{1pt}
\scriptsize
\renewcommand{\arraystretch}{0.82}
\setlength{\tabcolsep}{4pt}
\begin{tabularx}{\textwidth}{llCCCCCC}
\toprule
\multicolumn{8}{l}{\textbf{(a) Full Video-MME Duration Breakdown (Short / Medium / Long Accuracy \%, $n{=}900$ per tier)}} \\
\midrule
 & & \multicolumn{3}{c}{\textbf{0-Vis-KV (100\% Visual KV Evicted)}} & \multicolumn{3}{c}{\textbf{Window@10\% (90\% Visual KV Evicted)}} \\
\cmidrule(lr){3-5}\cmidrule(lr){6-8}
\textbf{Model} & \textbf{Method} & \textbf{Short} & \textbf{Medium} & \textbf{Long} & \textbf{Short} & \textbf{Medium} & \textbf{Long} \\
\midrule
Qwen3.8-27B & Full-KV Oracle & \multicolumn{6}{c}{72.67\% (Short) \; / \; 61.44\% (Medium) \; / \; 53.22\% (Long)} \\
 & Vanilla & 37.33 & 32.56 & 31.44 & 54.22 & 50.56 & 46.44 \\
 & StreamingVLM & 53.00 & 52.89 & 50.00 & 56.67 & 53.89 & 52.44 \\
\rowcolor{gray!10} \cellcolor{white} & \textbf{\textsc{ReSink}} & \textbf{53.67} & \textbf{53.78} & \textbf{50.33} & \textbf{57.89} & \textbf{55.11} & \textbf{52.89} \\
\midrule
Qwen3.6-35B & Full-KV Oracle & \multicolumn{6}{c}{77.34\% (Short) \; / \; 67.56\% (Medium) \; / \; 57.33\% (Long)} \\
 & Vanilla & 49.11 & 47.67 & 44.00 & 60.11 & 56.11 & 51.22 \\
 & StreamingVLM & 55.44 & 54.44 & 50.56 & 61.11 & 58.11 & 52.33 \\
\rowcolor{gray!10} \cellcolor{white} & \textbf{\textsc{ReSink}} & \textbf{56.89} & \textbf{56.67} & \textbf{54.00} & \textbf{62.44} & \textbf{60.22} & \textbf{55.89} \\
\bottomrule
\end{tabularx}
\vspace{4pt}

\setlength{\tabcolsep}{4pt}
\begin{tabularx}{\textwidth}{lCCC}
\toprule
\multicolumn{4}{l}{\textbf{(b) Qwen3.8-27B Full-Scale Mid-CoT Eviction Metrics (Score\% / \texttt{</think>} Closure\% / Loop\%)}} \\
\midrule
\textbf{Regime / Method} & \textbf{GSM8K ($n{=}200$)} & \textbf{MATH-500 ($n{=}452$)} & \textbf{HumanEval ($n{=}164$)} \\
\midrule
Full-KV Oracle & 97.50 / 99.5 / 1.5 & 78.10 / 88.9 / 17.5 & 93.90 / 95.7 / 7.3 \\
Win Vanilla & 86.00 / 99.5 / 4.5 & 54.43 / 80.5 / 28.1 & 61.58 / 85.4 / 18.9 \\
Win Zero-Val Sink & 85.50 / 99.5 / 1.0 & 53.98 / 85.6 / 17.7 & 64.64 / \textbf{94.5} / \textbf{8.5} \\
Win StreamingLLM & 86.00 / \textbf{99.5} / \textbf{0.5} & 55.97 / 86.1 / 13.3 & 70.12 / 93.9 / \textbf{8.5} \\
\rowcolor{gray!10}\textbf{Win \textsc{ReSink}} & \textbf{87.50} / 99.0 / 1.5 & \textbf{58.41} / \textbf{87.8} / \textbf{12.8} & \textbf{70.73} / 93.9 / 13.4 \\
\bottomrule
\end{tabularx}
\end{table}

\begin{table}[!htbp]
\centering
\caption{\textbf{Structural Generation Stability and Deep Reasoning Under KV Truncation.} Valid SWE command rate, raw 4-key JSON validity, and \texttt{<think>} loop rate across pure-attention controls and five hybrid models.}
\label{tab:edge}
\vspace{2pt}
\scriptsize
\setlength{\tabcolsep}{0pt}
\begin{tabular*}{\textwidth}{@{\extracolsep{\fill}} lcccccc}
\toprule
\textbf{Model} & \textbf{SWE Valid Cmd} & \textbf{SWE Valid Cmd} & \textbf{Raw JSON OK} & \textbf{Raw JSON OK} & \textbf{\texttt{<think>} Loop} & \textbf{\texttt{<think>} Loop} \\
 & (Vanilla 0-KV) & (+\textsc{ReSink}) & (Vanilla 0-KV) & (+\textsc{ReSink}) & (Van. / SL) & (+\textsc{ReSink}) \\
\midrule
Qwen3-4B / 30B (Pure Attn) & 100.0\% & --- & 100.0\% & --- & 0.0\% & --- \\
\midrule
Qwen3.8-27B & 0.0\% & \textbf{100.0\%} & 70.0\% & \textbf{97.5\%} (F1 $3.4\times$) & 28.1\% (SL: 0\% close) & \textbf{3.1\%} (37.5\% close) \\
Qwen3.5-27B & 0.0\% & \textbf{97.5\%} & 2.5\% & \textbf{100.0\%} & 78.1\% & \textbf{0.0\%} \\
Qwen3.6-35B-A3B & 85.0\% & \textbf{100.0\%} & 25.0\% & \textbf{100.0\%} (F1 $5.1\times$) & 56.3\% & \textbf{0.0\%} \\
Qwen3.5-2B & 8.3\% & \textbf{100.0\%} & 64.6\% & \textbf{93.8\%} & 39.6\% & \textbf{0.0\%} \\
Granite-4.0-H-350M & 0.0\% & \textbf{100.0\%} & 2.1\% & \textbf{43.8\%} & --- & \textbf{0.0\%} \\
\bottomrule
\end{tabular*}
\end{table}

\subsection{Continuous Batching and Production Engine Serving}
\label{sec:systems}
\label{sec:sys_kernel}
\label{sec:sys_goodput}
\label{sec:sys_vllm}

\begin{figure}[!htbp]
  \centering
  \includegraphics[width=\textwidth]{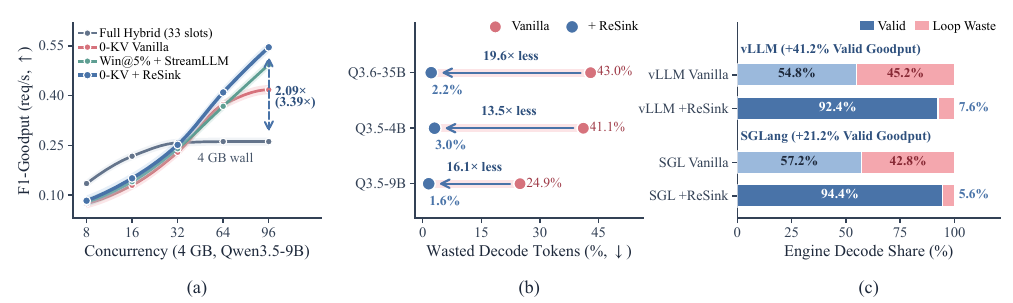}
  \vspace{-10pt}
  \caption{\textbf{System-Level Concurrency Scaling and Production Engine Serving.} \textbf{(a)} F1-weighted goodput across batch concurrencies ($8\to 96$) in a $4\text{\,GB}$ paged pool on Qwen3.5-9B. \textbf{(b)} Share of decoded tokens wasted on repetition loops at 96 concurrency. \textbf{(c)} Valid versus loop-wasted decode token share in unmodified vLLM 0.29 and SGLang 0.5.}
  \label{fig:systems}
\end{figure}

Figure~\ref{fig:systems}(a--b) and Table~\ref{tab:systems}(a) evaluate continuous batching in a fixed $4\text{\,GB}$ paged KV pool at 96 concurrency across Qwen3.5-4B, Qwen3.5-9B, and Qwen3.6-35B.
Full hybrid caching saturates at 33--44 slots, whereas Window@5\% and 0-KV eviction expand concurrency to 118--170 slots but lose up to $43.0\%$ of decoded tokens to repetition loops.
\textsc{ReSink} cuts loop-wasted tokens by $13.5\times$--$19.6\times$, lifting 0-KV valid goodput, defined as non-looping completed requests per second, by up to $3.39\times$ on Qwen3.5-9B while lowering $P_{99}$ latency from $66.65\text{\,s}$ to $19.48\text{\,s}$.

We deploy \textsc{ReSink} as a runtime hook inside unmodified vLLM 0.29.0 and SGLang 0.5.16.
On mixed serving traffic in Figure~\ref{fig:systems}(c), the hook raises valid decode share from $54.8\%$ to $92.4\%$ in vLLM and from $57.2\%$ to $94.4\%$ in SGLang.
On $16\text{K}$--$24\text{K}$ LongBench requests under SnapKV@10\% in Table~\ref{tab:systems}(b), \textsc{ReSink} cuts peak KV memory by $9.49\times$ and wall time by $4.11\times$--$4.80\times$ while matching or exceeding Full-KV QA F1 in both engines; under SGLang Win@10\%, loop rates stay elevated across all methods because dropping $90\%$ of early tokens removes code context rather than boundary sinks.

\begin{table}[!htbp]
\centering
\caption{\textbf{Continuous-Batching Throughput and Production vLLM / SGLang Serving.}}
\label{tab:systems}
\vspace{2pt}
\scriptsize
\renewcommand{\arraystretch}{0.86}
\setlength{\tabcolsep}{4pt}
\begin{tabularx}{\textwidth}{lXccccc}
\toprule
\multicolumn{7}{l}{\textbf{(a) Continuous Batching Under a $4\text{\,GB}$ Paged Pool (96 Concurrency, $\text{max\_tok}=512$)}} \\
\midrule
\textbf{Model} & \textbf{Serving Policy} & \textbf{Max Slots} & \textbf{Loop \% ($\downarrow$)} & \textbf{Wasted Tok. \% ($\downarrow$)} & \textbf{Valid Goodput (req/s, $\uparrow$)} & \textbf{$P_{99}$ (s, $\downarrow$)} \\
\midrule
Qwen3.5-4B & Full Hybrid Cache & 33 & 4.17 & 6.81 & 1.589 & 57.91 \\
 & Window@5\% Vanilla & 136 & 11.46 & 19.48 & 4.296 & 19.78 \\
 & Window@5\% + StreamingLLM & 136 & 5.21 & 7.91 & 4.593 & 19.81 \\
\rowcolor{gray!10} \cellcolor{white} & \textbf{Window@5\% + \textsc{ReSink}} & 141 & \textbf{1.04} & \textbf{1.52} & \textbf{4.792} & 19.82 \\
 & 0-KV Vanilla & 163 & 25.00 & 41.09 & 3.658 & 19.68 \\
\rowcolor{gray!10} \cellcolor{white} & \textbf{0-KV + \textsc{ReSink}} & \textbf{170} & 2.08 & 3.04 & 4.779 & \textbf{19.67} \\
\midrule
Qwen3.5-9B & Full Hybrid Cache & 33 & 0.00 & 0.00 & 1.440 & 66.65 \\
 & Window@5\% Vanilla & 136 & 9.38 & 15.98 & 4.451 & 19.54 \\
 & Window@5\% + StreamingLLM & 136 & 4.17 & 6.43 & 4.709 & 19.54 \\
\rowcolor{gray!10} \cellcolor{white} & \textbf{Window@5\% + \textsc{ReSink}} & 141 & 3.12 & 4.67 & 4.761 & 19.54 \\
 & 0-KV Vanilla & 163 & 14.58 & 24.90 & 4.207 & 19.49 \\
\rowcolor{gray!10} \cellcolor{white} & \textbf{0-KV + \textsc{ReSink}} & \textbf{170} & \textbf{1.04} & \textbf{1.55} & \textbf{4.878} & \textbf{19.48} \\
\midrule
Qwen3.6-35B & Full Hybrid Cache & 44 & 1.56 & 2.59 & 1.218 & 51.72 \\
 & Window@5\% Vanilla & 118 & 25.00 & 42.81 & 1.250 & 38.39 \\
 & Window@5\% + StreamingLLM & 118 & 15.62 & 25.03 & 1.407 & 38.38 \\
\rowcolor{gray!10} \cellcolor{white} & \textbf{Window@5\% + \textsc{ReSink}} & 123 & 4.69 & 6.84 & 1.589 & 38.38 \\
 & 0-KV Vanilla & 130 & 25.00 & 42.96 & 1.252 & \textbf{38.33} \\
\rowcolor{gray!10} \cellcolor{white} & \textbf{0-KV + \textsc{ReSink}} & \textbf{136} & \textbf{1.56} & \textbf{2.19} & \textbf{1.643} & 38.34 \\
\bottomrule
\end{tabularx}
\vspace{4pt}

\setlength{\tabcolsep}{3pt}
\begin{tabularx}{\textwidth}{lXccccccc}
\toprule
\multicolumn{9}{l}{\textbf{(b) Production Engines on $16\text{K}$--$24\text{K}$ LongBench (Qwen3.5-9B, 64 Requests, $\text{max\_tok}=256$)}} \\
\midrule
\textbf{Engine} & \textbf{Serving Policy} & \textbf{Wall (s, $\downarrow$)} & \textbf{TTFT (ms, $\downarrow$)} & \textbf{Peak KV (GB, $\downarrow$)} & \textbf{Loop \% ($\downarrow$)} & \textbf{Goodput (req/s, $\uparrow$)} & \textbf{QA F1 \% ($\uparrow$)} & \textbf{Code \% ($\uparrow$)} \\
\midrule
vLLM 0.29.0 & Cold Re-prefill (Full-KV) & 49.27 & 535.9 & 42.03 & 15.62 & 1.10 & 59.94 & 55.86 \\
 & Win@10\% Vanilla & 11.28 & 92.4 & 4.49 & 20.31 & 4.52 & 20.21 & 21.17 \\
 & Win@10\% + StreamingLLM & 10.76 & 82.7 & 4.49 & 17.19 & 4.92 & 18.13 & 20.08 \\
\rowcolor{gray!10} \cellcolor{white} & \textbf{Win@10\% + \textsc{ReSink} Hook} & 10.40 & 73.3 & 4.49 & \textbf{7.81} & \textbf{5.67} & 29.18 & 27.65 \\
 & SnapKV@10\% Vanilla & 11.73 & 94.4 & 4.43 & 15.62 & 4.61 & 59.22 & 18.05 \\
 & SnapKV@10\% + StreamingLLM & 10.79 & 83.5 & 4.43 & 15.62 & 5.00 & 57.68 & 18.39 \\
\rowcolor{gray!10} \cellcolor{white} & \textbf{SnapKV@10\% + \textsc{ReSink} Hook} & \textbf{10.26} & \textbf{72.6} & \textbf{4.43} & 12.50 & 5.46 & \textbf{59.94} & \textbf{31.00} \\
\midrule
SGLang 0.5.16 & Cold Re-prefill (Full-KV) & 41.35 & 463.3 & 42.03 & 17.19 & 1.28 & 59.94 & 56.09 \\
 & Win@10\% Vanilla & 10.20 & \textbf{75.7} & 4.49 & 20.31 & 5.00 & 17.60 & 42.58 \\
 & Win@10\% + StreamingLLM & 9.97 & 80.2 & 4.49 & 21.88 & 5.02 & 17.45 & 41.68 \\
\rowcolor{gray!10} \cellcolor{white} & \textbf{Win@10\% + \textsc{ReSink} Hook} & 10.12 & 80.4 & 4.49 & 23.44 & 4.84 & 28.29 & 48.67 \\
 & SnapKV@10\% Vanilla & 10.01 & 76.5 & 4.43 & 18.75 & 5.20 & 57.30 & 49.15 \\
 & SnapKV@10\% + StreamingLLM & \textbf{9.85} & 76.6 & 4.43 & \textbf{17.19} & \textbf{5.38} & 54.80 & 43.68 \\
\rowcolor{gray!10} \cellcolor{white} & \textbf{SnapKV@10\% + \textsc{ReSink} Hook} & 10.06 & 81.7 & \textbf{4.43} & 18.75 & 5.17 & \textbf{61.54} & \textbf{51.19} \\
\bottomrule
\end{tabularx}
\end{table}

\section{Verbatim Qualitative Case Studies}
\label{app:cases}

We present three verbatim generation examples from our structural-stability and reasoning benchmarks (Table~\ref{tab:edge}), illustrating how desynchronized recurrent states trigger distinct failure modes under Vanilla eviction and StreamingLLM, and how zero-slot \textsc{ReSink} restores valid generation.

\begin{casebox}{Case 1: SWE Agent Compaction (Qwen3.8-27B, 0-KV)}
\small
\textit{Setting:} Five turns of \texttt{pytest}/\texttt{git diff} tool logs ($\sim 2.8\text{K}$ tokens) are compacted to zero KV slots; the model must emit a single executable verification command.
\tcblower
\small
\noindent\textcolor{failred}{\textbf{Vanilla 0-KV}} ($0.0\%$ valid rate, infinite symbol loop):\\[2pt]
\texttt{pytest -m < < < < < < < < < < < < < < < < < < < < < < < < < < < < < < ...}

\vspace{5pt}
\noindent\textcolor{passgreen}{\textbf{\textsc{+\,ReSink}}} ($100.0\%$ valid rate, exact executable command):\\[2pt]
\texttt{CMD: pytest test\_file.py --port 8080 --k target\_function}
\end{casebox}

\begin{casebox}{Case 2: Native \texttt{<think>} Reasoning under Sliding-Window Eviction (Qwen3.8-27B, Window@5\%)}
\small
\textit{Setting:} Native \texttt{enable\_thinking=True} reasoning after $95\%$ KV eviction. Post-RoPE StreamingLLM pins token~$0$ but leaves the window-seam short-convolution buffer polluted, inducing telegraphic syntax degradation and preventing \texttt{</think>} closure.
\tcblower
\small
\noindent\textcolor{failred}{\textbf{+\,StreamingLLM}} ($0.0\%$ \texttt{</think>} closure, $28.1\%$ loops, telegraphic syntax):\\[2pt]
\texttt{"We need answer user's request. Need think in English? User English. Need analyze session history. They ask: Based on session history, answer both parts concisely after thinking..."}

\vspace{5pt}
\noindent\textcolor{passgreen}{\textbf{\textsc{+\,ReSink}}} ($37.5\%$ \texttt{</think>} closure, $3.1\%$ loops, fluent reasoning):\\[2pt]
\texttt{"The user is asking me two questions based on ``session history.'' Let me look at what's provided in the conversation. Looking at the conversation, there is no prior session history provided..."}
\end{casebox}

\begin{casebox}{Case 3: Strict 4-Key JSON on a NoPE Hybrid (Granite-4.0-H-350M)}
\small
\textit{Setting:} Strict 4-key JSON extraction on a positionless (NoPE) Mamba-2 hybrid, showing that uncleaned convolution state corrupts output under both Vanilla and StreamingLLM.
\tcblower
\small
\noindent\textcolor{failred}{\textbf{Vanilla 0-KV}} (degenerates into colon-free Python set syntax):\\[2pt]
\texttt{\{"answer", "topic", "verified", "source"\}}

\vspace{5pt}
\noindent\textcolor{failred}{\textbf{Window@5\% + StreamingLLM}} (nested quote corruption and truncation):\\[2pt]
\texttt{\{"answer": "\{'answer': '4-4-4-4', 'topic': 'archive\_loaded', 'verified': true, 'source': 'archive\_loaded'\}"}

\vspace{5pt}
\noindent\textcolor{passgreen}{\textbf{\textsc{+\,ReSink}}} (clean, valid 4-key JSON):\\[2pt]
\texttt{\{"answer": "1-2 years", "topic": "Art", "verified": true, "source": "Art blog"\}}
\end{casebox}